%% file: iclr2027_conference.tex
\documentclass{article} 
\usepackage{iclr2027_conference,times}
\usepackage{enumitem}
\usepackage{graphicx}
\usepackage{booktabs}
\usepackage{multirow}
\usepackage{amssymb}
\usepackage{algorithm}
\usepackage{algpseudocode}
\usepackage{svg}
\usepackage{wrapfig}
\input{math_commands.tex}

\usepackage{hyperref}
\usepackage{url}

\title{Real-Time Action Chunking \\for Relative-Action Robot Policies}

\author{Anlan Yu$^{1}$, Zaishu Chen$^{2}$, Shanshan Wang$^{3}$, Zhiqing Hong$^{4}$, Peili Song$^{5}$ \\
\textbf{Haotian Wang$^{2}$, Desheng Zhang$^{3}$, Tian He$^{2}$, Yi Ding$^{6}$, Daqing Zhang$^{1,7}$} \\[2mm]
\small $^{1}$Peking University\quad $^{2}$JD Logistics \quad $^{3}$Rutgers University \quad $^{4}$HKUST (Guangzhou) \\
\small $^{5}$Nankai University \quad $^{6}$University of Texas at Dallas \quad $^{7}$Institut Polytechnique de Paris, \\[1mm]
}

\iclrfinalcopy 
\begin{document}

\maketitle

\begin{abstract}
Relative-action representations offer an appealing action space for robot
learning, as they reduce dependence on a specific robot configuration and facilitate scalable robot-free data collection. In such policies, each action chunk is expressed relative to its
initial end-effector pose, referred to as the anchor pose. Deploying these
policies on robots requires real-time execution for fast and continuous
operation. Existing real-time execution methods achieve this by aligning the
overlapping actions of consecutive chunks. 
However, for relative-action policies, such alignment does not ensure consistent absolute target poses because consecutive chunks use different anchor poses. Controller tracking error can further shift these anchors during execution, introducing additional cross-chunk inconsistency.
Robot-free demonstrations make this problem more
challenging, as they provide no direct supervision for deployment-time
tracking errors.
In this work, we introduce \textbf{RRTC}, a tracking-error-aware \textbf{R}elative-action \textbf{R}eal-\textbf{T}ime \textbf{C}hunking framework. RRTC re-expresses the overlapping trajectory of the preceding chunk relative to the robot's realized pose, thereby preserving cross-chunk absolute-target consistency. It further conditions action generation on the tracking error, allowing the policy to adapt accordingly. To enable such training with robot-free demonstration data, RRTC synthesizes pseudo tracking errors from temporal offsets along demonstration trajectories.
Experiments across diverse simulated and real-world manipulation tasks show that RRTC enables smoother and more efficient real-time execution while maintaining robust task performance. Source code is available at \url{https://anonymous.4open.science/r/RRTC-ICLR-2141}.
\end{abstract}

\input{1_introduction}

\input{2_relatedwork}

\input{3_Preliminary}

\input{4_Method}

\input{5_experiment}

\input{6_conclusion}

\newpage

\subsection*{AI use statement}

In this work, we used generative AI tools to assist in the writing of proofs, design or provide feedback on research methodology or experiments, implement methods, assist with translation, support qualitative and thematic data analysis, and interpret results. 
We did not use generative AI tools to generate synthetic data sets, help develop theoretical models or conceptual frameworks, formulate mathematical claims, provide critical ingredients for proving mathematical claims, propose or refine hypotheses, or clean and reformat dataset. 
Additionally, we used generative AI tools for brainstorming, literature-search assistance, drafting and editing parts of the manuscript, and improving its clarity and readability. 
We have reviewed all AI-assisted work. All AI-assisted suggestions and generated text were critically reviewed, revised, and verified by the authors, including checking technical claims and relevant literature against the original sources. LLM-generated code was verified and tested for correctness by authors.
We take responsibility for the final content of this work, including text, claims or artifacts produced with the aid of generative AI.


\subsection*{Ethics statement}



This work strictly adheres to the ICLR Code of Ethics. This work focuses on robot learning algorithms and system design, using robot demonstration data collected by human operators. All experiments are conducted in controlled laboratory environments and are intended solely for research purposes. The study does not involve human-subject research, and we do not anticipate concerns related to harmful applications, discrimination, bias, fairness, privacy, security, legal compliance, or research integrity. Any data released with this work will be carefully reviewed and shared with appropriate ethical and privacy considerations. We also disclose and appropriately manage any potential conflicts of interest or sponsorship.

\subsection*{Reproducibility statement}



We provide detailed descriptions of the proposed RRTC framework, training procedure, and implementation settings in the main paper and appendix. The experimental setups, benchmark tasks, evaluation protocols, controller configurations, and metrics are also documented in detail to facilitate reproduction of our simulation and real-robot experiments. Additional per-task results and ablation details are included in the appendix. An anonymous implementation and the relevant experimental configurations are provided in the paper.



\bibliography{iclr2027_conference}
\bibliographystyle{iclr2027_conference}

\input{AA_Appendix}

\end{document}

%% file: math_commands.tex
\usepackage{amsmath,amsfonts,bm}

\def\eqref#1{equation~\ref{#1}}

\def\1{\bm{1}}

\DeclareMathAlphabet{\mathsfit}{\encodingdefault}{\sfdefault}{m}{sl}
\SetMathAlphabet{\mathsfit}{bold}{\encodingdefault}{\sfdefault}{bx}{n}



%% file: 1_introduction.tex
\vspace{-1em}
\section{Introduction}
\label{sec:intro}
\vspace{-1em}

Recent advances in imitation learning have enabled robots to acquire complex manipulation skills from human demonstrations, while robot-free demonstration collection has emerged as an attractive approach for scaling such data. In this setting, human operators record trajectories using
handheld devices rather than teleoperating physical robots~\citep{chi2024universal},
and the resulting actions are commonly represented in a relative-action
space~\citep{feng2026demystifying}. Specifically, each action chunk is
expressed with respect to the end-effector pose at the beginning of the chunk,
which we refer to as the anchor pose. This representation reduces dependence
on a particular robot coordinate frame and has been adopted by several recent
large-scale robot-free manipulation datasets~\citep{liu2025fastumi,liu2026rdt2}.
Relative-action policies are therefore becoming an increasingly important
paradigm for scalable robot policy learning.

Deploying these policies on physical robots, however, requires responsive
real-time execution. Modern visuomotor policies, including
Vision-Language-Action~(VLA) models, often incur non-negligible inference
latency. If the robot remains idle while waiting for each new action chunk, execution becomes slow and responses to environmental changes are delayed~\citep{hao2026bio}. Real-time execution methods therefore
generate the next chunk asynchronously while the robot continues executing the
current one. Because consecutive chunks are generated independently from different
observations, they may predict different trajectories over their overlapping
time steps, causing abrupt target pose changes and robot jitter at chunk handover~\citep{black2025real}. 
Existing real-time chunking methods address this problem effectively in the absolute-action setting by aligning the overlapping predictions of consecutive chunks, thereby promoting smooth handovers~\citep{black2025real,black2025training,tang2025vlash,wang2026real}.

\begin{figure}[t]
    \centering
    \includegraphics[width=\linewidth]{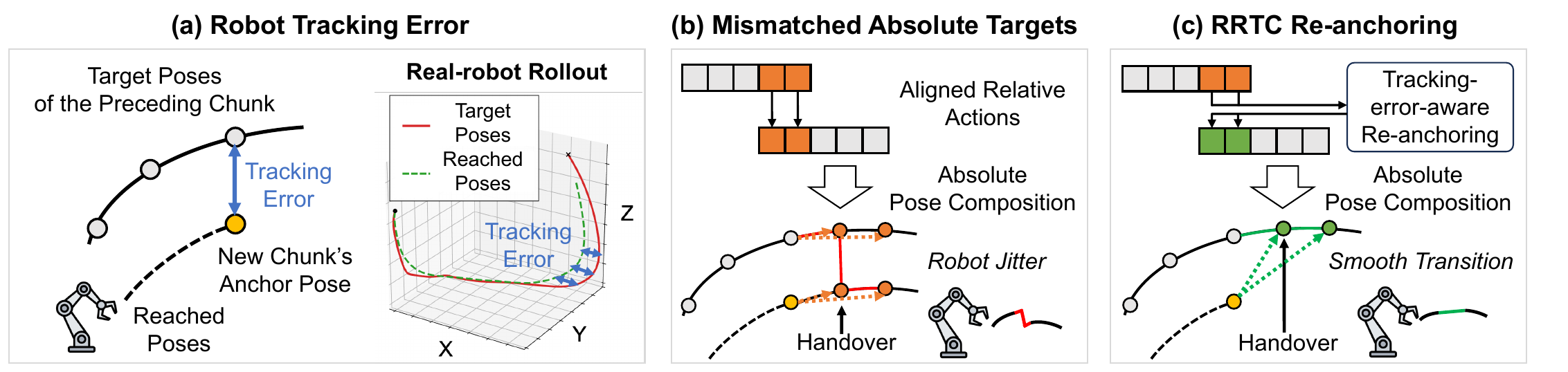}
    \vspace{-2em}
\caption{
(a) Tracking error shifts new chunk's anchor from the target pose of the preceding chunk.
(b) Aligned relative actions can correspond to mismatched absolute targets, causing robot jitter.
(c) RRTC re-anchors the overlapping relative actions, restoring absolute target consistency.
}
    \label{fig:fig_iclr_teaser}
    \vspace{-1em}
\end{figure}

However, directly applying this alignment strategy to relative-action policies
leads to two new problems. 
First, unlike an absolute action, a relative action does not
uniquely determine a physical target pose, since its target also depends on the
chunk's anchor pose. Consecutive chunks are anchored at different robot poses.
During execution, controller tracking error can further shift the new chunk's
anchor pose because the robot may not exactly reach the target pose~\citep{dawson1990robust,klanvcar2007tracking}, as shown in
Figure~\ref{fig:fig_iclr_teaser}~(a). As illustrated in
Figure~\ref{fig:fig_iclr_teaser}~(b), even when the overlapping relative actions
of two chunks are aligned, they can still correspond to different absolute
target poses. This mismatch introduces a discontinuity in the target poses and
causes robot jitter at handover. In other words, action-space consistency does
not guarantee target-space consistency for relative-action
policies. 
Second, addressing this mismatch also introduces a training challenge. During deployment, the tracking error can be computed from the difference between the target and reached robot poses. Robot-free demonstrations, however, contain only reached demonstration trajectories and therefore provide no direct supervision for such deployment-time errors.

We address these challenges with \textbf{RRTC}, a tracking-error-aware
\textbf{R}elative-action \textbf{R}eal-\textbf{T}ime \textbf{C}hunking
framework built on three key ideas. 
First, RRTC re-anchors the overlapping actions from the preceding chunk with respect to
the reached anchor of the new chunk, preserving the same absolute target
poses despite tracking-induced anchor shifts, as illustrated in
Figure~\ref{fig:fig_iclr_teaser}~(c).
The resulting re-anchored actions are then used as a fixed prefix for generating the new
chunk. 
Second, RRTC explicitly conditions action generation on the current tracking
error, enabling the generated suffix to adapt to the robot's deviation from
the target trajectory.
Third, since robot-free demonstrations contain no tracking-error supervision,
RRTC synthesizes pseudo tracking errors from temporal offsets along
demonstration trajectories and constructs the corresponding re-anchored
prefixes and training targets.
Together, these designs preserve cross-chunk absolute-target consistency
while enabling the policy to adapt to deployment-time tracking errors,
leading to smoother, faster, and more reliable real-time execution.
In summary, our contributions are threefold:


\begin{itemize}[leftmargin=*, nosep]

    \item We identify and formulate a previously overlooked failure mode in
    real-time execution of relative-action policies: controller tracking error
    shifts the action anchor, such that aligning relative actions across chunks
    does not guarantee consistency of their absolute target poses.

    \item We propose \textbf{RRTC}, a tracking-error-aware real-time chunking
framework that preserves cross-chunk absolute targets through re-anchoring and
adapts future action generation to tracking error, using pseudo errors
synthesized from demonstration trajectories for training.

    \item We extensively evaluate RRTC across simulated and real-world tasks under diverse execution conditions, demonstrating
higher task success, faster execution, and smoother robot motion.
\end{itemize}



%% file: 2_relatedwork.tex
\section{Related Work}
\label{sec:related_work}
\vspace{-1em}

\paragraph{Visuomotor Policies and Action Chunking.}
Recent visuomotor policies~\citep{fu2024mobile,team2024octo,chi2025diffusion}, 
including Vision-Language-Action (VLA) models~\citep{kim2024openvla,intelligence2025pi_}, 
have enabled increasingly complex robot manipulation~\citep{sun2026hugin, yu2026towards}. 
Flow-based policies, such as Diffusion Policy and $\pi_{0.5}$, are widely adopted in these systems for modeling 
multimodal action distributions~\citep{chi2025diffusion,intelligence2025pi_,bjorck2025gr00t}, 
and constitute the policy class considered in this work.
These policies commonly employ action chunking~\citep{zhao2023learning,kim2025fine,chi2025diffusion,
intelligence2025pi_,bjorck2025gr00t}, where the policy predicts a sequence of future actions at each inference step.

\vspace{-1em}
\paragraph{Robot-Free Demonstration Learning and Relative-Action Policies.}
To enable scalable data collection and cross-embodiment generalization, recent works have explored robot-free demonstration learning. The Universal Manipulation Interface (UMI)~\citep{chi2024universal} develops a handheld demonstration-collection gripper. Owing to its high data-collection efficiency, this paradigm has inspired a growing number of large-scale datasets~\citep{liu2025fastumi, liu2026rdt2}.
Since robot absolute poses and joint states are unavailable during robot-free demonstrations, actions are typically represented in delta-action spaces~\citep{chi2024universal,team2024octo,kim2024openvla, yu2026wm}. As analyzed by~\citep{feng2026demystifying}, among such representations, the \textit{relative-action} representation~\citep{chi2024universal}, also referred to as \textit{chunk-wise delta}, achieves better performance by avoiding the accumulation of action errors. Accordingly, we focus on policies operating in this action space.

\vspace{-1em}
\paragraph{Real-Time Execution of Action-Chunking Policies.}
Real-time execution frameworks allow robots to execute during policy inference~\citep{black2025real,black2025training,tang2025vlash,arachchige2025sail,wang2026real}. A key challenge is maintaining consistency between chunks. RTC~\citep{black2025real} addresses this problem through test-time inpainting, which conditions the new chunk on an action prefix from the current chunk. To eliminate the additional inference overhead, Training-Time RTC (TT-RTC)~\citep{black2025training} trains the policy to directly condition on the action prefix. REMAC~\citep{wang2026real} further addresses both inter-chunk and intra-chunk consistency.
Despite these advances, existing methods do not explicitly account for robot tracking error during real-time execution of relative-action policies.

%% file: 3_Preliminary.tex
\section{Rethinking Real-Time Relative-Action Chunking}
\label{sec:problem_formulation}

\begin{figure}[h]
\vspace{-0.5em}
    \centering
    \includegraphics[width=0.9\linewidth]{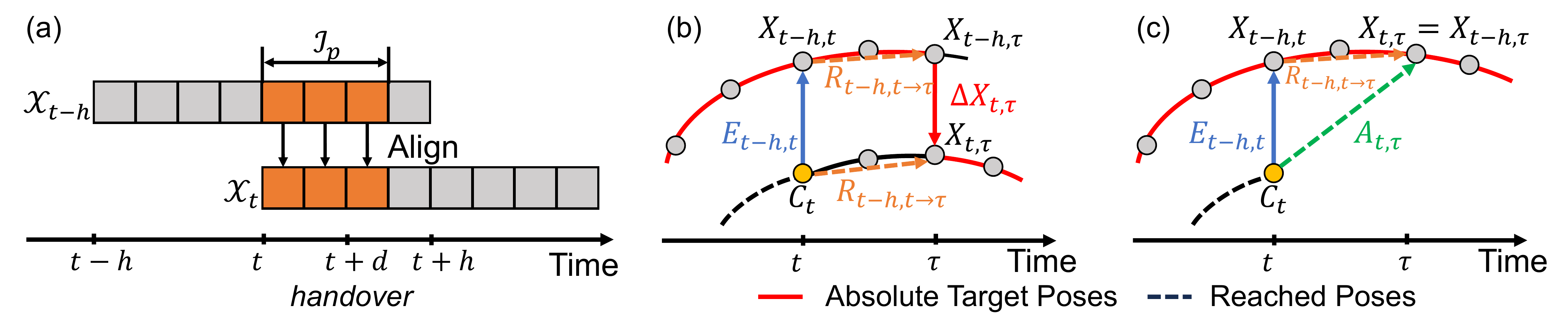}
    \vspace{-1.5em}
\caption{
(a) Illustration of real-time execution of absolute-action policies. (b) Tracking error shifts the anchor pose, causing cross-chunk inconsistency when the relative action is directly aligned.
(c) Tracking-error-aware relative action restores cross-chunk consistency.
}
    \label{fig:fig_preliminary_chunk_iclr}
    \vspace{-1em}
\end{figure}
\subsection{Preliminaries}

\paragraph{Real-Time Execution of Absolute-Action Policies.}
Consider a policy $\pi(\mathcal{X}_t\mid o_t)$ that predicts a chunk of absolute target poses 
$\mathcal{X}_t=\{X_{t,k}\}_{k=t}^{t+H-1}$, where $H$ denotes the prediction horizon,
$o_t$ is the observation at time step $t$, and $k$ denotes the intended execution time.
Each $X_{t,k}\in SE(3)$ specifies an end-effector target pose.

Real-time execution frameworks perform policy inference while the robot continues executing.
Let $d$ denote the inference delay and $h$ the \textit{execution horizon},
such that a new action chunk is generated every $h$ steps.
Specifically, while the robot is executing $\mathcal{X}_{t-h}$, the policy starts generating
the new chunk $\mathcal{X}_t$ at time step $t$ and returns it at $t+d$.
The two chunks overlap over
$\mathcal I=\{t,\dots,t-h+H-1\}$.
Once $\mathcal{X}_t$ becomes available at $t+d$, execution switches from the preceding chunk
to the new chunk.
Since $\mathcal{X}_t$ and $\mathcal{X}_{t-h}$ are generated independently, their target poses may be inconsistent over the overlapping interval $\mathcal I$.
At the handover step $t+d\in\mathcal I$, let
$\Delta X_{t+d}=X_{t-h,t+d}^{-1}X_{t,t+d}\in SE(3)$
denote the chunk shift.
It leads to a discontinuity when switching between chunks, causing robot jitter
and reducing execution efficiency.
Existing real-time execution frameworks~\citep{black2025real,black2025training,wang2026real}
seek to eliminate this discontinuity by aligning the overlapping target poses within a prefix window $\mathcal I_p=\{t,\dots,t+L_p-1\}$ through inference- or
training-time conditioning. 
Here, $L_p$ denotes the prefix horizon, and satisfies $d\le L_p\le h$.
Specifically, they align $X_{t,\tau}\approx X_{t-h,\tau}$, as shown in Figure~\ref{fig:fig_preliminary_chunk_iclr}~(a), such that
$\Delta X_\tau\approx I$ for $\tau\in\mathcal I_p$.




\vspace{-1em}
\paragraph{Relative-Action Chunking.}
Unlike the absolute-pose formulation above, a relative-action chunking policy $\pi(\mathcal{A}_t\mid o_t)$ predicts a chunk of relative pose actions $\mathcal{A}_t=\{A_{t,k}\}_{k=t}^{t+H-1}$. Each relative action $A_{t,k}\in SE(3)$ specifies an end-effector pose target relative to the anchor pose $C_t\in SE(3)$, given by the observed end-effector pose at time step $t$~\citep{chi2024universal}. For robot control, each relative action is composed with its anchor pose to obtain the corresponding absolute target pose $X_{t,k}=C_tA_{t,k}$~\citep{wang2026practical}.





\paragraph{Tracking Error.}
During physical robot execution, the reached end-effector pose may deviate from the target pose due to finite controller bandwidth, robot dynamics, and execution disturbances~\citep{chi2024universal,arachchige2025sail,zhao2026apex}. Such deviations generally persist and cannot be completely eliminated, especially during continuous and high-speed execution. Let $C_k\in SE(3)$ denote the reached end-effector pose at time step $k$. For an absolute target pose $X_{t,k}$ prescribed by the policy from observation $o_t$, the corresponding tracking error is expressed as $E_{t,k}=C_k^{-1}X_{t,k}\in SE(3)$, where $E_{t,k}=I$ indicates perfect tracking.

\subsection{Tracking Error in Real-Time Execution of Relative-Action Policies}
\label{sec:tracking_error_rtc}

\begin{wrapfigure}{r}{0.35\linewidth}
    \centering
    \vspace{-1em}
    \includegraphics[width=\linewidth]{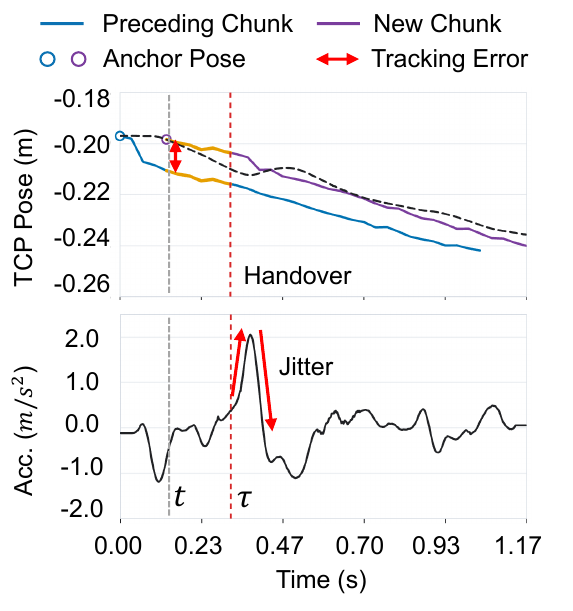}
        \vspace{-2em}
    \caption{Tracking error shifts the anchor pose, causing jitter.}
    \label{fig:fig_jitter}
    \vspace{-2em}
\end{wrapfigure}
For policies that directly predict absolute target poses, existing real-time execution methods preserve smooth chunk transitions by aligning the overlapping absolute target poses, i.e., $X_{t,\tau}\approx X_{t-h,\tau}$ for $\tau\in\mathcal I_p$. For relative-action policies, however, the new absolute target is given by $X_{t,\tau}=C_tA_{t,\tau}$. Therefore, maintaining the same cross-chunk target consistency requires $A_{t,\tau}\approx C_t^{-1}X_{t-h,\tau}$.

To interpret this, consider the absolute pose planned by the preceding chunk at time step $t$. The preceding chunk expects the robot to reach $X_{t-h,t}$, while the reached pose is $C_t$, which serves as the anchor of the new chunk. Their discrepancy is the tracking error $E_{t-h,t}=C_t^{-1}X_{t-h,t}$. We further denote the remaining relative actions planned by the preceding chunk from time $t$ to an overlapping time step $\tau$ as $R_{t-h,t\rightarrow\tau}=X_{t-h,t}^{-1}X_{t-h,\tau}$. Substituting these terms into the consistency condition gives
$    A_{t,\tau}
    \approx
    E_{t-h,t}R_{t-h,t\rightarrow\tau},$
as shown in Figure~\ref{fig:fig_preliminary_chunk_iclr}~(c). 
This reveals that the relative action required for cross-chunk consistency depends directly on the tracking error. Under perfect tracking, $E_{t-h,t}=I$, and the required action reduces to the remaining motion $R_{t-h,t\rightarrow\tau}$. When tracking error exists, however, using the remaining motion alone yields $X_{t,\tau}=C_t R_{t-h,t\rightarrow\tau}$ instead of the intended target $X_{t-h,\tau}=X_{t-h,t}R_{t-h,t\rightarrow\tau}$. Their target discrepancy is $\Delta X_{t,\tau}=X_{t-h,\tau}^{-1}X_{t,\tau}=R_{t-h,t\rightarrow\tau}^{-1}E_{t-h,t}^{-1}R_{t-h,t\rightarrow\tau}$, showing that tracking error induces a discontinuity at chunk handover, as shown in Figure~\ref{fig:fig_preliminary_chunk_iclr}~(b).
This effect is observed on a real robot, where the tracking-error-induced target discontinuity produces a pronounced acceleration spike at handover, as shown in Figure~\ref{fig:fig_jitter}.

%% file: 4_Method.tex
\section{RRTC: Real-Time Execution of Relative-Action Policies}
\label{sec:design}
\vspace{-1em}

\begin{figure}[t]
    \centering
    \includegraphics[width=0.9\linewidth]{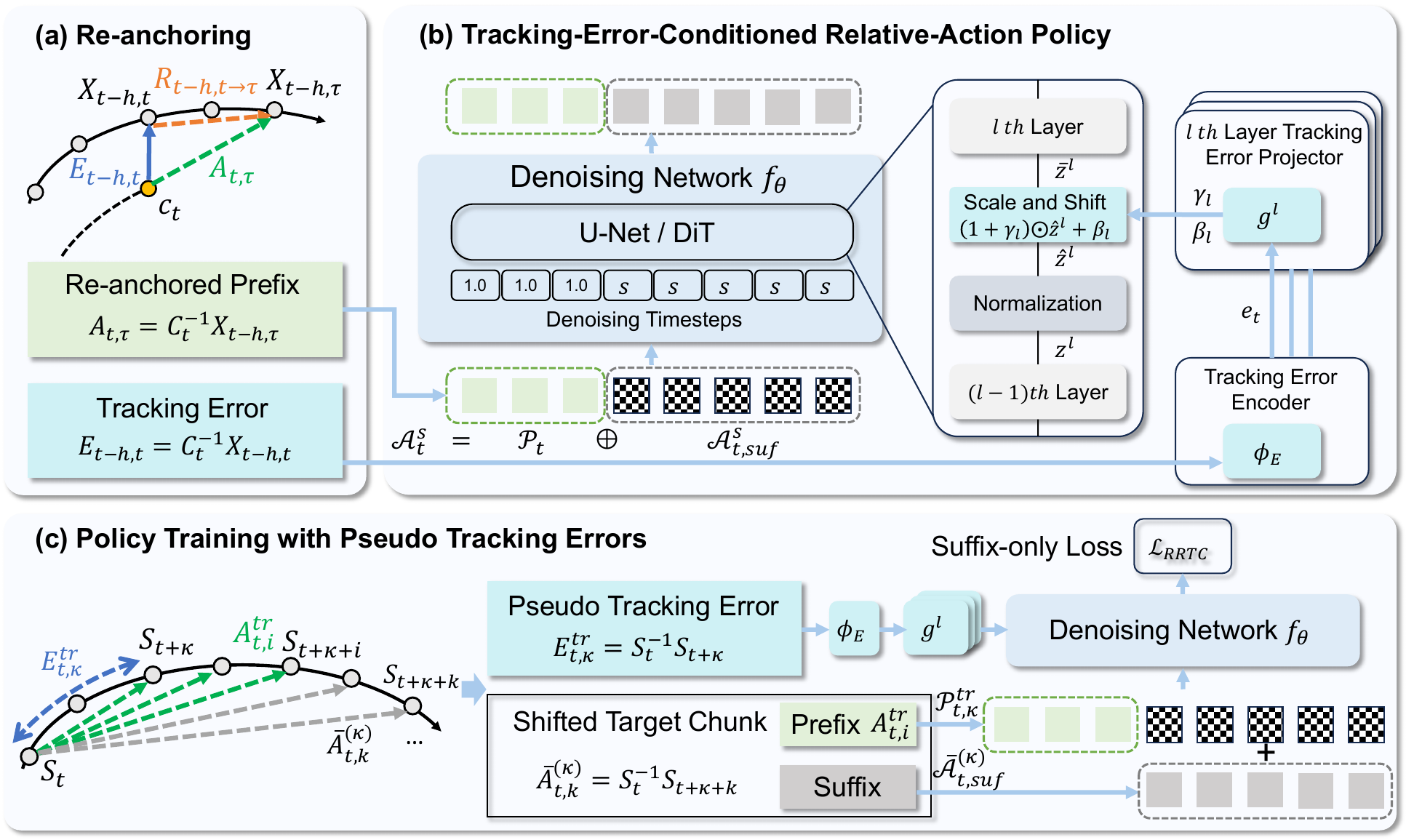}
    \vspace{-1em}
\caption{
\textbf{Overview of RRTC.}
(a) Re-anchoring preserves absolute targets under anchor shifts.
(b) The policy generates an action suffix conditioned on a fixed prefix and injected tracking error.
(c) Demonstration offsets provide pseudo tracking errors for training with robot-free demonstrations.
}
    \label{fig:method}
    \vspace{-1em}
\end{figure}

We present \textbf{RRTC}, a framework for real-time execution of
relative-action policies $\pi(\mathcal{A}_t \mid o_t)$, focusing on
flow-based policies as the policy backbone.
As illustrated in Figure~\ref{fig:method}, RRTC explicitly accounts for
tracking-error-induced changes in the action anchor to maintain consistent
absolute targets across chunk transitions.
It consists of three components: tracking-error-aware chunk re-anchoring,
tracking-error-conditioned relative-action policy, and policy training with pseudo tracking errors.

\vspace{-0.5em}
\subsection{Tracking-Error-Aware Chunk Re-Anchoring}
\label{subsec:tracking_error_reanchoring}
\vspace{-0.5em}

To maintain cross-chunk consistency, RRTC re-expresses the target poses of the preceding chunk relative to the current reached anchor pose $C_t$. 
Following the analysis in Section~\ref{sec:tracking_error_rtc} and shown in Figure~\ref{fig:fig_preliminary_chunk_iclr}~(c), for an overlapping timestep $\tau\in\mathcal I_p$, the re-anchored relative action is defined as
\begin{equation}
A_{t,\tau}
\triangleq
C_t^{-1}X_{t-h,\tau}
=
E_{t-h,t}\,R_{t-h,t\rightarrow\tau},
\qquad
\tau\in\mathcal I_p,
\label{eq:rrtc_reanchoring}
\end{equation}
where
$E_{t-h,t}=C_t^{-1}X_{t-h,t}$
is the tracking error at the current anchor, and
$R_{t-h,t\rightarrow\tau}=X_{t-h,t}^{-1}X_{t-h,\tau}$
denotes the remaining relative action of the preceding chunk.


By construction,
$C_t A_{t,\tau}=X_{t-h,\tau}$,
so re-anchoring changes only the relative representation of the preceding
chunk while preserving its planned absolute target poses over the prefix
window. RRTC therefore compensates for the tracking-error-induced anchor
shift without changing these targets, as illustrated in
Figure~\ref{fig:method}(a). We collect the re-anchored actions as
$\mathcal{P}_t=\{A_{t,\tau}\}_{\tau\in\mathcal I_p}$.
In the following subsection, $\mathcal{P}_t$ is kept as a fixed prefix during the
generation of the new relative-action chunk, while the tracking error
$E_{t-h,t}$ is separately provided to the policy as an explicit execution
condition.

\vspace{-0.5em}
\subsection{Tracking-Error-Conditioned Relative-Action Policy}
\label{subsec:tracking_error_conditioned_policy}
\vspace{-0.5em}

RRTC conditions the relative-action policy on the latest observation $o_t$, the re-anchored prefix $P_t$, and the tracking-error condition $e_t$, yielding $\mathcal{A}_t \sim \pi_\theta(\cdot \mid o_t, \mathcal{P}_t, e_t)$, as shown in Figure~\ref{fig:method}~(b). For flow-based policies, $\pi_\theta$ is instantiated by a conditional generation model $f_\theta(\mathcal{A}_t^{s}, s \mid o_t, \mathcal{P}_t, e_t)$, where $\mathcal{A}_t^{s}$ and $s$ denote the intermediate action state and flow timestep, respectively.

\vspace{-1em}
\paragraph{Re-Anchored Prefix Conditioning.}
Following TT-RTC~\citep{black2025training}, RRTC adopts hard-prefix
conditioning for action generation. Unlike directly using the actions within
the prefix window of the preceding chunk, RRTC first re-anchors these actions
according to the tracking error, yielding the re-anchored prefix
$\mathcal{P}_t=\{A_{t,\tau}\}_{\tau\in\mathcal I_p}$. During training, we uniformly
sample the prefix horizon
$L_p\sim\mathcal{U}\{0,\ldots,L_p^{\max}\}$, exposing the policy to different
prefix lengths that may arise from varying inference delays.
Let $\mathcal{A}_t^s$ denote the intermediate state of the new action chunk at
flow step $s$. RRTC fixes its first $L_p$ actions to the
re-anchored prefix $P_t$, while only the remaining $H-L_p$ suffix actions are
noised and generated. Specifically, as shown in Figure~\ref{fig:method}~(b),
\begin{equation}
\mathcal{A}_t^s
=
\underbrace{\mathcal{P}_t}_{\text{fixed prefix}}
\oplus
\underbrace{\mathcal{A}_{t,\mathrm{suf}}^s}_{\text{generated suffix}},
\label{eq:rrtc_prefix_conditioning}
\end{equation}
where $\oplus$ denotes temporal concatenation and
$\mathcal{A}_{t,\mathrm{suf}}^s$ denotes the intermediate state of the suffix at
generation step $s$. Thus, $\mathcal{P}_t$ remains unchanged throughout the generation
process, while $\mathcal{A}_{t,\mathrm{suf}}^s$ is progressively denoised or transported
to produce the suffix $\mathcal{A}_{t,\mathrm{suf}}$. The final output action chunk is therefore
$\mathcal{A}_t=\mathcal{P}_t\oplus \mathcal{A}_{t,\mathrm{suf}}$.
Since the fixed prefix satisfies
$C_t A_{t,\tau}=X_{t-h,\tau}$ for $\tau\in\mathcal I_p$, preserving $\mathcal{P}_t$
throughout generation preserves the absolute targets planned by the preceding
chunk over the prefix window. Thus, it ensures
that the new chunk begins with a absolute trajectory that is consistent with the
preceding chunk after absolute target recovery.

\vspace{-1em}

\paragraph{Tracking-Error Injection.}
Re-anchored prefix conditioning alone does not explicitly condition suffix
generation on the current tracking error. Although the tracking error is
already contained in the re-anchored prefix, it enters the generation model
only through the fixed action tokens. The model must therefore extract this information from the prefix representation for generating the remaining actions.
To provide a direct conditioning pathway, RRTC introduces a tracking-error
injection module that explicitly represents the tracking error
as a global condition. Specifically, we encode the tracking-error transform as
$e_t=\phi_E\!\left(E_{t-h,t}\right),$
where $\phi_E(\cdot)$ maps the tracking-error to a condition
embedding. We therefore treat $e_t$ as a global execution condition and inject it into
the intermediate features of the flow backbone so that the tracking error can
directly modulate suffix generation throughout the network. Specifically, for the $\ell$-th network block with
hidden feature $z^\ell$, we obtain layer-wise scale and shift modulation parameters and apply
\begin{equation}
\begin{aligned}
\left(\gamma^\ell_e,\beta^\ell_e\right)
=
g^\ell_e(e_t), 
\quad
\bar z^\ell
=
\left(1+\gamma^\ell_e\right)
\odot
\operatorname{Norm}(z^\ell)
+
\beta^\ell_e ,
\end{aligned}
\label{eq:rrtc_tracking_error_modulation}
\end{equation}
Here, $g^\ell(\cdot)$ denotes the condition projection for the $\ell$-th
network block. This feature-level modulation makes the tracking error directly
available throughout the generation process, allowing the flow
dynamics to adapt the generated suffix to the current tracking error. This 
conditioning branch can be combined with the original timestep conditioning
of flow-based policies and can be added to pretrained models using
zero-initialized modulation parameters, thereby preserving the pretrained
behavior at the beginning of adaptation. Further implementation details are
provided in Appendix~\ref{app:implement_details}.



\vspace{-0.5em}
\subsection{Policy Training with Pseudo Tracking Errors}
\vspace{-0.5em}
\begin{wrapfigure}{r}{0.35\linewidth}
    \centering
    \vspace{-3em}   
    \includegraphics[width=\linewidth]{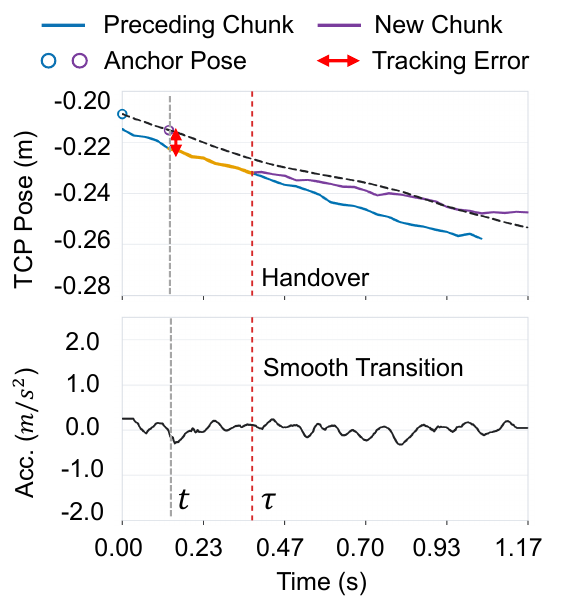}
    \vspace{-2em} 
    \caption{Execution with RRTC.}
    \label{fig:fig_smooth}
    \vspace{-2em}
\end{wrapfigure}
At deployment, the tracking error $E_{t-h,t}$ can be computed directly from
the target pose and the reached end-effector pose,
whereas robot-free demonstrations provide only reached end-effector
trajectories. This creates a mismatch between the tracking-error conditions
available during training and those encountered at deployment.
To bridge this gap, RRTC synthesizes pseudo tracking
errors as a temporal offset along a demonstration
trajectory, as shown in Figure~\ref{fig:method}~(c).
Consider a demonstration
$\mathcal{T}=\{(o_t,S_t)\}_{t=0}^{T}$, where $S_t\in SE(3)$ denotes the
demonstration trajectory. We sample a temporal offset
$\kappa\sim \mathcal{U}\{0,1,...,\kappa_{max}\}$, retain $o_t$ and $S_t$ as the current
observation and reached pose, and regard $S_{t+\kappa}$ as the planned
handover pose. The resulting pseudo tracking-error is
\begin{equation}
E^{\mathrm{tr}}_{t,\kappa}
=
S_t^{-1}S_{t+\kappa}.
\label{eq:rrtc_pseudo_tracking_error}
\end{equation}

Following the same re-anchoring operation used at deployment, we construct
the corresponding training prefix as
$a^{\mathrm{tr}}_{t,i}
=
E^{\mathrm{tr}}_{t,\kappa}
\left(S_{t+\kappa}^{-1}S_{i}\right) 
=
S_t^{-1}S_{i},
 i\in\mathcal \{t+\kappa,...,t+\kappa+L_p-1\},$
and denote the fixed prefix by
$\mathcal{P}^{\mathrm{tr}}_{t,\kappa}
=\{A^{\mathrm{tr}}_{t,i}\}_{i=t+\kappa}^{t+\kappa+L_p-1}$.
The target relative-action chunk is defined as
$\bar A^{(\kappa)}_{t,j}
=
S_t^{-1}S_{j},
j\in \{t+\kappa,\ldots,t+\kappa+H-1\},$
with
$\bar{ \mathcal{A}}_t^{(\kappa)}
=\{\bar A^{(\kappa)}_{t,j}\}_{j=t+\kappa}^{t+\kappa+H-1}$.
By construction, the target actions over the conditioned prefix satisfy
$A^{\mathrm{tr}}_{t,i}=\bar A^{(\kappa)}_{t,i}$. We therefore partition the
training target into the fixed prefix and the remaining suffix:
$\bar{ \mathcal{A}}_t^{(\kappa)}
=
\mathcal{P}^{\mathrm{tr}}_{t,\kappa}
\oplus
\bar{\mathcal{A}}^{(\kappa)}_{t,\mathrm{suf}},$
where $\oplus$ denotes temporal concatenation and
$\bar{\mathcal{A}}^{(\kappa)}_{t,\mathrm{suf}}$ denotes the action suffix to be generated.
Following the hard-prefix conditioning scheme described in
Section~\ref{subsec:tracking_error_conditioned_policy},
$\mathcal{P}^{\mathrm{tr}}_{t,\kappa}$ remains clean and fixed throughout generation, while only the suffix is noised. 
RRTC retains the original diffusion or flow-matching objective of the
underlying policy, while applying the prediction loss only to the generated
suffix. Let $\mathcal{M}_{\mathrm{suf}}$ denote a binary mask that is zero over the
fixed prefix and one over the generated suffix. The training objective is
\begin{equation}
\mathcal{L}_{\mathrm{RRTC}}
=
\mathbb{E}_{\mathcal{T},t,\kappa,s}
\left[
\left\|
\mathcal{M}_{\mathrm{suf}}
\odot
\left(
f_\theta
\left(
\mathcal{A}_t^s,s
\mid
o_t,e^{\mathrm{tr}}_{t,\kappa}
\right)
-
y_t^s
\right)
\right\|_2^2
\right],
\label{eq:rrtc_training_objective}
\end{equation}
where $y_t^s$ denotes the standard denoising target. The prefix serves only as a fixed conditioning
context and is excluded from the loss. By sampling different
temporal offsets $\kappa$, RRTC exposes the policy to a range of pseudo
tracking-error conditions.
We validate the pseudo tracking error design using real-robot replay
data with diverse controller setups (Appendix~\ref{sec:pseudo_error_validation}). Matching each measured
tracking error to the closest temporal-offset deviation explains $91.8\%$ of
the tracking error, while the actual tracking error of $99.8\%$ of replay samples  lies within the range covered by the temporal offsets $\kappa\in\{0,\ldots,4\}$.

Combining all the above designs, our method compensates for the tracking-error-induced anchor shift and restores cross-chunk target consistency, as shown in Figure~\ref{fig:fig_smooth}. Despite the tracking error between the planned and reached anchor poses, the absolute target poses of the preceding and new chunks remain continuous at handover, avoiding acceleration jitter and enabling faster and more reliable robot execution.

%% file: 5_experiment.tex
\section{Experiments}
\label{sec:evaluations}
\vspace{-1em}


\paragraph{Evaluation Metrics.}
We evaluate RRTC in terms of task success, execution efficiency, and motion smoothness.
We report \textit{Success Rate} (\textbf{SR}~$\uparrow$) for task reliability.
For execution efficiency, we use \textit{Throughput-with-Regret} (\textbf{TPR}~$\uparrow$)~\citep{arachchige2025sail} in simulation, while reporting the average completion time (\textbf{Time}~$\downarrow$) over successful rollouts in real-world experiments.
For motion smoothness, we report \textit{Log Dimensionless Jerk} (\textbf{LDLJ}~$\uparrow$)~\citep{balasubramanian2011robust}.
Detailed definitions are provided in Appendix~\ref{app:evaluation_metrics}.

\vspace{-1em}

\paragraph{Baselines.}
(1) \textbf{Naive Async}, which directly performs asynchronous chunk execution without explicit cross-chunk consistency handling;
(2) \textbf{Temporal Ensemble}~\citep{zhao2023learning}, which smooths execution by averaging overlapping actions from recent chunks;
(3) \textbf{TT-RTC}~\citep{black2025training}, which conditions action generation on the prefix inherited from the preceding chunk; and
(4) \textbf{REMAC}~\citep{wang2026real}, which addresses inter- and intra-chunk inconsistency through masked action chunking.
None of these methods explicitly models tracking-error-induced anchor shifts under relative-action policies.
Detailed descriptions are provided in Appendix~\ref{app:baseline_details}.

\vspace{-0.5em}
\subsection{Simulation Environment}
\vspace{-0.5em}

\paragraph{Experiment Setup.}
We evaluate RRTC on the Robomimic~\citep{mandlekar2021matters} and
MimicGen~\citep{mandlekar2023mimicgen} benchmarks across five 
tasks: \textit{Lift}, \textit{Can}, \textit{Stack}, \textit{Square}, and
\textit{Mug}.
These tasks span basic pick-and-place, precision-sensitive placement, and
longer-horizon manipulation; detailed task descriptions are provided in
Appendix~\ref{sec:sim_task_details}.
We use Diffusion Policy~\citep{chi2025diffusion} as the policy backbone for all
methods and convert the demonstrated end-effector trajectories into 
relative-action representations.
Each policy is trained with two random seeds and evaluated over 100 rollouts per
seed.
For all controller, execution-speed, and inference-delay sweeps, we use the same
trained policy and vary only the corresponding execution setting.
Detailed execution parameters and implementation settings are provided in
Appendix~\ref{sec:sim_execution_details}.

\begin{figure}[t]
    \centering
    \includegraphics[width=0.9\linewidth]{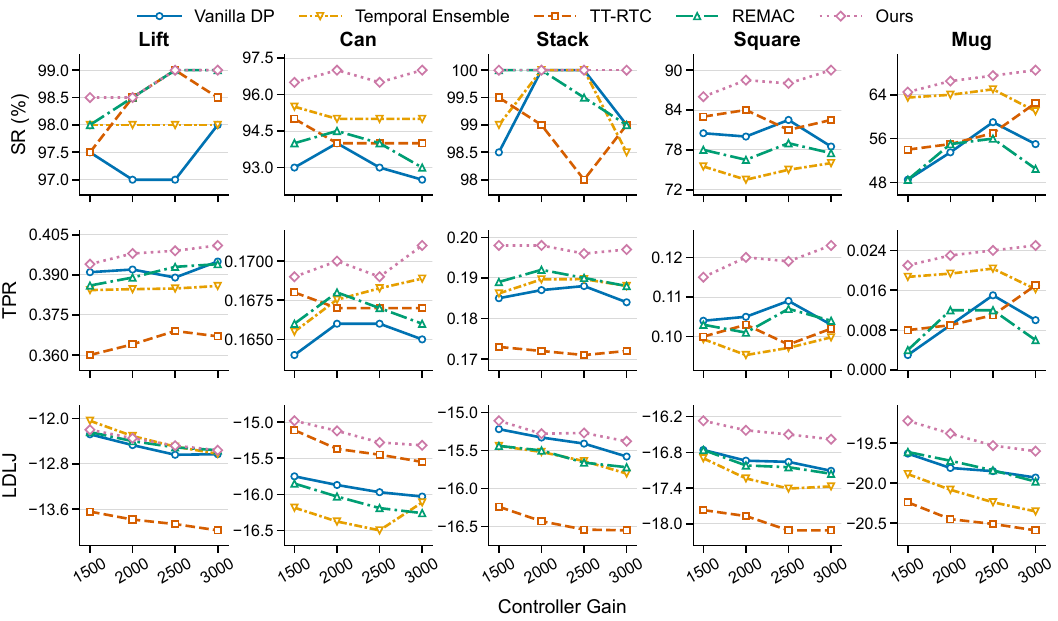}
    \vspace{-1em}
\caption{
\textbf{Simulation performance under different controller gains.} Columns correspond to the five manipulation tasks, and rows report success rate (\textbf{SR}), throughput-with-regret (\textbf{TPR}), and log dimensionless jerk (\textbf{LDLJ}), respectively. Higher values indicate better performance for all metrics.
}
    \label{fig:controller_sweep}
    \vspace{-1em}
\end{figure}

\begin{figure}[h]
    \centering
    \includegraphics[width=0.9\linewidth]{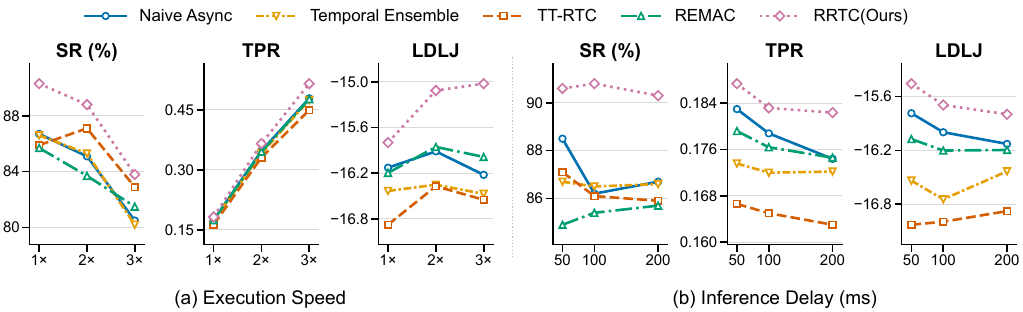}
    \vspace{-1em}
\caption{
\textbf{Average performance across the five tasks} under 
(a) different execution speeds and (b) different inference delays.
All other execution and controller settings are fixed within each sweep.
}
\label{fig:speed_delay_sweep}
\vspace{-1em}
\end{figure}

\vspace{-1em}
\paragraph{Results.}
We evaluate RRTC under diverse tracking-error distributions induced by two complementary factors: controller gains and execution speeds. Varying the controller gain alters the resulting tracking behavior~(Appendix~\ref{app:tracking_error_distribution}), while increasing the execution speed can also shift the tracking-error distribution. We further vary the inference delay to evaluate robustness to computation latency.

\emph{RRTC performs consistently across controller gains.}
We vary the controller gain over 1500, 2000, 2500, and 3000 to induce different tracking-error distributions. As shown in Figure~\ref{fig:controller_sweep}, RRTC consistently maintains strong SR, TPR, and LDLJ. Averaged across tasks and gains, RRTC reaches an SR of $90.1\%$,
compared with $86.3\%$ for TT-RTC and $86.2\%$ for Temporal Ensemble. The gains are modest on Lift and Stack, where success rates are already near saturation, but become larger on the more challenging Square and Mug tasks. Relative to the strongest baseline, the gain-averaged SR improvements are $5.5$ and $3.4$ percentage points, respectively. By mitigating cross-chunk inconsistency at handover, RRTC reduces motion jitter and unnecessary corrective movements, enabling more continuous trajectory execution and improving both task robustness and execution efficiency.

\emph{RRTC sustains its advantage under speed-induced tracking-error shifts.}
We vary the execution speed while keeping the controller fixed
(Appendix~\ref{app:controller_selection} for details), thereby inducing
different tracking-error distributions under the same controller.
Across the tested speeds, RRTC maintains strong overall results. As shown in
Figure~\ref{fig:speed_delay_sweep}(a), RRTC achieves the highest average SR,
reaching $90.3\%$, $88.8\%$, and $83.8\%$ at
$1\times$, $2\times$, and $3\times$, respectively. At $3\times$, its
task-averaged TPR is $0.516$, a $7.7\%$ relative improvement over the
strongest TPR baseline, while its task-averaged LDLJ is $0.96$ higher than
the strongest LDLJ baseline. Complete per-task results are provided in
Appendix~\ref{app:sim_results_speed}.

\emph{RRTC remains effective under varying inference delays.}
We vary the inference delay over $50$, $100$, and $200$\,ms while
keeping the controller and execution speed fixed, to evaluate robustness
to latency during real-time execution. As shown in
Figure~\ref{fig:speed_delay_sweep}(b), RRTC achieves the highest
task-averaged SR, TPR, and LDLJ at each tested delay. Complete per-task
results are provided in Appendix~\ref{app:sim_results_delay}.

\paragraph{Ablation Study.}
\begin{wraptable}{r}{0.45\linewidth}
\vspace{-3em}
\centering
\caption{
Average ablation results.
}
\label{tab:ablation}
\footnotesize
\setlength{\tabcolsep}{3pt}
\renewcommand{\arraystretch}{0.98}

\begin{tabular}{lccc}
    \toprule
    \textbf{Variant}
    & \textbf{SR$\uparrow$}
    & \textbf{TPR$\uparrow$}
    & \textbf{LDLJ$\uparrow$} \\
    \midrule

    Full RRTC
    & \textbf{90.3}
    & \textbf{0.182}
    & \textbf{-15.80} \\

    w/o Re-anchoring
    & 85.3
    & 0.171
    & -16.88 \\

    w/o Prefix Cond.
    & 87.0
    & 0.170
    & -16.22 \\

    w/o TE Injection
    & 87.5
    & 0.172
    & -16.00 \\

    w/o Pseudo-error
    & 86.4
    & 0.168
    & -16.16 \\

    TT-RTC + Re-anchoring 
    & 85.6
    & 0.165
    & -16.98 \\

    REMAC + Re-anchoring
    & 84.2
    & 0.171
    & -16.31 \\

    \bottomrule
    \vspace{-2em}
\end{tabular}

\end{wraptable}
We ablate the major components of RRTC in Table~\ref{tab:ablation}.
Removing re-anchoring causes substantial performance degradation, reducing SR from $90.3\%$ to $85.3\%$ and LDLJ from $-15.80$ to
$-16.88$, highlighting the importance of compensating for
tracking-error-induced anchor shifts. Removing prefix conditioning,
tracking-error injection, or pseudo-error training reduces SR to $87.0\%$,
$87.5\%$, and $86.4\%$, respectively, showing that these components provide
complementary benefits. Moreover, adding re-anchoring alone to TT-RTC or REMAC
achieves only $85.6\%$ and $84.2\%$ SR, respectively, remaining below the full
RRTC and indicating that re-anchoring is necessary but insufficient by itself.
Detailed descriptions and per-task results are provided in Appendix~\ref{app:sim_results_ablation}.

\vspace{-0.5em}
\subsection{Real-World Evaluation}
\vspace{-0.5em}

\paragraph{Experiment Setup.}
\begin{figure}[h]
    \centering
    \includegraphics[width=0.9\linewidth]{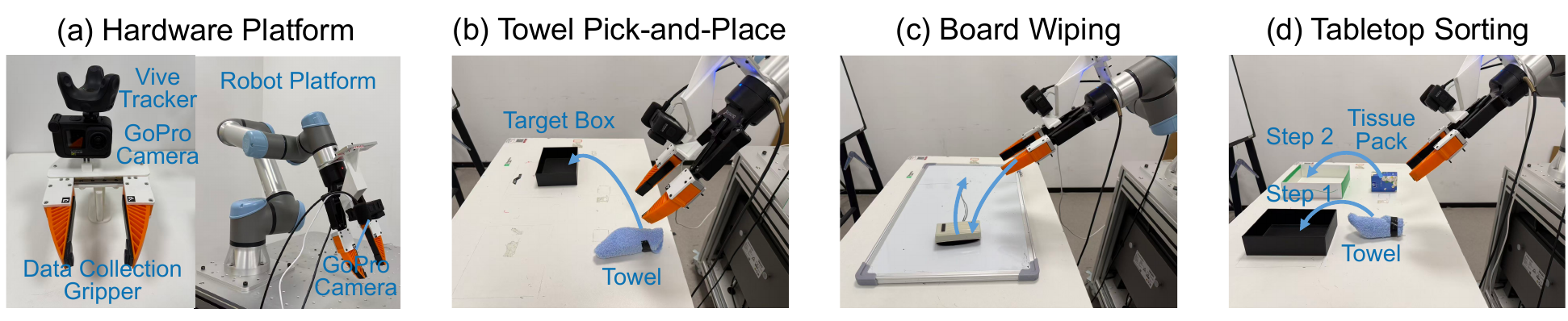}
    \vspace{-1em}
    \caption{\textbf{Real-world setup.}
    (a) UMI-style robot-free data collection and the physical robot platform.
    (b)--(d) Evaluation tasks: Towel Pick-and-Place, Board Wiping, and Tabletop Sorting.}
    \label{fig:fig_real_setup}
    \vspace{-1em}
\end{figure}

We collect demonstrations using a UMI gripper, with an HTC Vive tracker~\citep{borges2018htc} for gripper-pose tracking.
For physical execution, we use a UR7e arm equipped with a Robotiq 2F-140 gripper, as shown in Figure~\ref{fig:fig_real_setup}(a). We use $\pi_{0.5}$~\citep{intelligence2025pi_} as the base policy and fine-tune only the action expert. 
We evaluate three complementary tasks, as shown in Figure~\ref{fig:fig_real_setup}(b)--(d):
\textit{(1) Towel Pick-and-Place}, which requires grasping and transporting a deformable towel to a target region;
\textit{(2) Board Wiping}, which requires maintaining contact while wiping a marked line on a whiteboard; and
\textit{(3) Tabletop Sorting}, which requires sequentially picking and placing two objects into their corresponding target boxes.
These tasks respectively cover deformable, contact-rich, and multi-step manipulation. 
For each task, we collect 100 demonstration episodes for policy adaptation and perform 30 evaluation rollouts.
Detailed task definitions and success criteria are provided in Appendix~\ref{app:real_tasks}.

\input{tables/T_real_results_main}

\vspace{-1em}
\begin{figure}[h]
    \centering
    \includegraphics[width=0.9\linewidth]{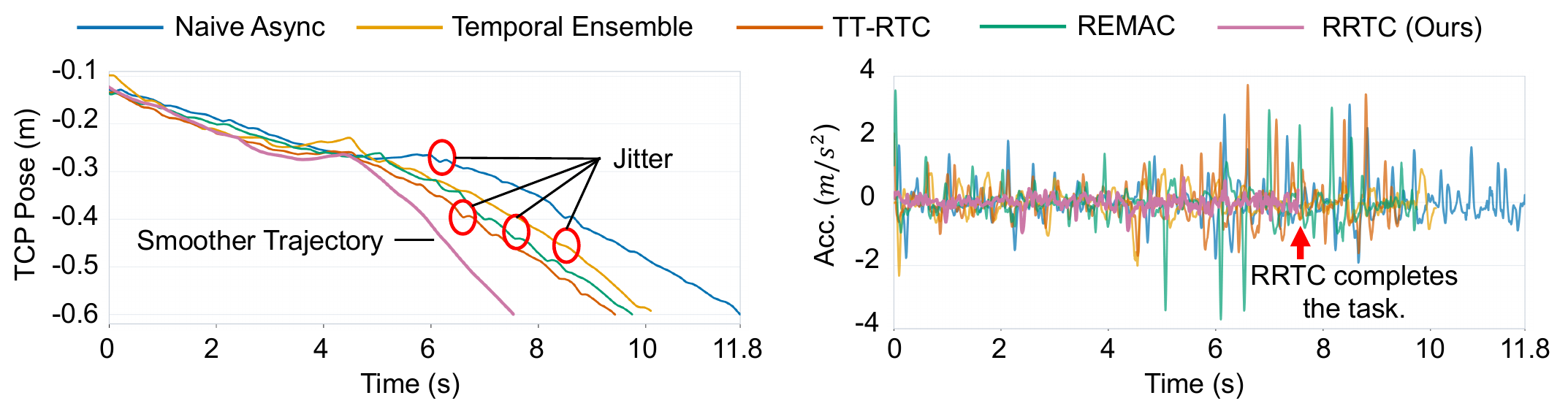}
    \vspace{-1em}
    \caption{
    \textbf{Real-robot rollout trajectories.}
    Pose along the $x$-axis (left) and the corresponding acceleration (right) during a representative Towel Pick-and-Place rollout. Each trajectory is shown until the corresponding rollout completes; the horizontal axis spans the longest rollout.
    }
    \label{fig:fig_real_rollout}
\end{figure}

\vspace{-1em}
\paragraph{Results.}
Table~\ref{tab:real-robot-results} summarizes the results.
RRTC achieves strong performance across task success, execution efficiency, and motion smoothness.
On \textit{Towel Pick-and-Place}, where success rates are already saturated for most methods, RRTC reduces the completion time to $8.23$\,s, compared with $10.54$--$12.84$\,s for the baselines, while achieving the best LDLJ.
The advantage is more pronounced on the more challenging tasks.
On \textit{Board Wiping}, RRTC achieves an $86.7\%$ success rate, outperforming the strongest baseline by $20.0$ percentage points, while reducing the completion time to $7.75$\,s.
On \textit{Tabletop Sorting}, RRTC likewise achieves the highest success rate of $80.0\%$, together with the shortest completion time of $25.56$\,s and the best LDLJ.
By mitigating cross-chunk discontinuities, RRTC reduces abrupt corrective motions that interrupt task progress, enabling more continuous execution and thereby shortening task completion time.

Figure~\ref{fig:fig_real_rollout} further illustrates this behavior through a representative Towel Pick-and-Place rollout.
Compared with the baselines, RRTC produces a smoother TCP trajectory with fewer abrupt changes and substantially smaller acceleration fluctuations.
Its peak absolute acceleration is approximately $0.96\,\mathrm{m/s^2}$, compared with $2.32$--$3.72\,\mathrm{m/s^2}$ for the baselines.
This trajectory-level comparison further illustrates that RRTC mitigates abrupt motion changes during real-time chunk transitions.

%% file: tables/T_real_results_main.tex
\vspace{-1em}


\begin{table}[h]
\centering
\caption{
Real-robot results. Time and LDLJ are reported as mean $\pm$ sample
standard deviation over successful trials. The best result in each row
is shown in bold.
}
\label{tab:real-robot-results}
\scriptsize
\setlength{\tabcolsep}{3.5pt}
\renewcommand{\arraystretch}{1.08}

\begin{tabular}{llccccc}
\toprule
Task
& Metric
& Naive Async
& Temporal Ensemble
& TT-RTC
& REMAC
& RRTC (Ours) \\
\midrule

\multirow{3}{*}{Pick-and-place}
& Success (\%) $\uparrow$
& \textbf{100.0}
& \textbf{100.0}
& \textbf{100.0}
& 96.7
& \textbf{100.0} \\

& Time (s) $\downarrow$
& $12.46 \pm 1.28$
& $10.54 \pm 0.72$
& $11.09 \pm 0.58$
& $12.84 \pm 1.58$
& $\mathbf{8.23 \pm 0.60}$ \\

& LDLJ $\uparrow$
& $-27.49 \pm 0.72$
& $-26.63 \pm 0.68$
& $-26.95 \pm 0.45$
& $-27.46 \pm 0.55$
& $\mathbf{-26.26 \pm 0.66}$ \\

\midrule

\multirow{3}{*}{Board Wiping}
& Success (\%) $\uparrow$
& 50.0
& 46.7
& 66.7
& 43.3
& \textbf{86.7} \\

& Time (s) $\downarrow$
& $12.80 \pm 2.45$
& $16.75 \pm 1.91$
& $11.90 \pm 2.93$
& $14.41 \pm 1.85$
& $\mathbf{7.75 \pm 1.23}$ \\

& LDLJ $\uparrow$
& $-27.40 \pm 0.71$
& $-28.25 \pm 0.72$
& $-27.00 \pm 0.94$
& $-27.54 \pm 0.58$
& $\mathbf{-25.66 \pm 0.77}$ \\

\midrule

\multirow{3}{*}{Tabletop Sorting}
& Success (\%) $\uparrow$
& 66.7
& 50.0
& 70.0
& 73.3
& \textbf{80.0} \\

& Time (s) $\downarrow$
& $39.89 \pm 3.30$
& $42.72 \pm 9.11$
& $39.42 \pm 4.42$
& $42.39 \pm 2.77$
& $\mathbf{25.56 \pm 2.48}$ \\

& LDLJ $\uparrow$
& $-31.41 \pm 0.57$
& $-31.45 \pm 1.24$
& $-31.37 \pm 0.62$
& $-31.46 \pm 0.55$
& $\mathbf{-30.07 \pm 0.48}$ \\

\bottomrule
\end{tabular}
\end{table}

%% file: 6_conclusion.tex
\vspace{-1em}
\section{Conclusion and Future Work}
\vspace{-1em}

We study real-time execution of relative-action robot policies and show that
aligning overlapping relative actions alone does not guarantee cross-chunk consistency under controller tracking error. To address this
problem, we propose RRTC, which combines tracking-error-aware
re-anchoring, conditioned action generation, and pseudo tracking-error
training. Experiments demonstrate smoother
and more robust execution across diverse setups. More broadly,
our results highlight the importance of accounting for action representation
when designing real-time chunking methods.

RRTC focuses on generating smooth and consistent target poses across action
chunks, but does not explicitly reason about contact forces during execution.
Similar to RTC, TT-RTC, and REMAC, it assumes that the robot controller can
safely track the generated target poses. However, the robot may be physically prevented from reaching a pose. Combining RRTC with compliant or impedance control, force-aware safety mechanisms, or contact-aware policies is therefore an important direction for future work.

%% file: AA_Appendix.tex
\appendix
\section{Details of the Tracking-Error Injection Module}
\label{app:implement_details}

\paragraph{Tracking-Error Injection with Denoising-Step Conditioning.}

Section~\ref{subsec:tracking_error_conditioned_policy} describes the
tracking-error injection mechanism in isolation to highlight how tracking
error modulates intermediate network features. For backbones that already
provide a generation-step conditioning pathway~\citep{ho2020denoising, perez2018film, peebles2023scalable}, RRTC incorporates the tracking-error embedding into this existing
pathway rather than introducing a separate modulation branch.

Following Section~\ref{subsec:tracking_error_reanchoring}, we define
$E_{t-h,t}=C_t^{-1}X_{t-h,t}$ and extract its Lie-algebra coordinates
$(\mathbf{v}_t,\boldsymbol{\omega}_t)\in\mathbb{R}^{6}$.
We normalize these components and append their magnitudes:
\begin{equation}
\mathbf{r}_t =
\left[
\frac{\mathbf{v}_t}{s_p},
\frac{\boldsymbol{\omega}_t}{s_R},
\frac{\|\mathbf{v}_t\|_2}{s_p},
\frac{\|\boldsymbol{\omega}_t\|_2}{s_R}
\right]
\in\mathbb{R}^{8}.
\label{eq:tracking_error_representation}
\end{equation}
We set $s_p=0.05\,\mathrm{m}$ and $s_R=0.5\,\mathrm{rad}$ to match
the physical action scales of the Robosuite \texttt{OSC\_POSE}
controller~\citep{zhu2020robosuite} in Robomimic and Mimicgen, where a unit normalized action corresponds to a maximum
per-step translation of $0.05\,\mathrm{m}$ and rotation of
$0.5\,\mathrm{rad}$, respectively.
Non-pose components, such as gripper commands, are excluded.

A two-layer MLP shared across blocks encodes the tracking error:
\begin{equation}
e_t=\phi_E(E_{t-h,t})
=
W_{E,2}\operatorname{SiLU}
\left(W_{E,1}\mathbf{r}_t+b_{E,1}\right)+b_{E,2}.
\label{eq:tracking_error_encoder}
\end{equation}
Its output matches the dimension of the original timestep
condition $\phi_s(s)$ and is added to it before computing
the block-specific scale and shift:
\begin{equation}
\left(\gamma_e^\ell,\beta_e^\ell\right)
=
g_e^\ell\!\left(\phi_s(s)+e_t\right),
\label{eq:combined_film_parameters}
\end{equation}
where $g_e^\ell$ is the backbone's existing modulation projection,
with other conditioning inputs omitted for brevity.
The error encoder has dimensions $8\rightarrow256\rightarrow256$
for Diffusion Policy and $8\rightarrow1024\rightarrow1024$ for
$\pi_{0.5}$.
In Diffusion Policy, the combined embedding enters the
U-Net~\citep{ronneberger2015u} condition encoders alongside the
observation features.
In $\pi_{0.5}$, it enters the Action Expert's AdaRMSNorm pathway
based on RMSNorm~\citep{zhang2019root}.

\paragraph{Policy Training with Pretrained Backbones.}
Similar to TT-RTC~\citep{black2025training}, RRTC supports starting from a
pretrained relative-action policy and introduces re-anchored prefix
conditioning and tracking-error injection during fine-tuning.
To ensure that the added error encoder initially preserves the
pretrained conditioning, we zero-initialize its final layer:
$W_{E,2}=0$ and $b_{E,2}=0$.
This follows the principle of introducing new conditioning branches
with zero initial contribution~\citep{zhang2023adding}.

Consequently, $e_t=0$ for any tracking-error input, and
Eq.~\ref{eq:combined_film_parameters} reduces to
\begin{equation}
\left(\gamma_e^\ell,\beta_e^\ell\right)
=
g_e^\ell\!\left(\phi_s(s)\right).
\end{equation}
The modulation parameters therefore retain their pretrained values.
For otherwise identical inputs and prefix conditioning, the added
tracking-error pathway leaves the model's initial output unchanged.
Fine-tuning then learns how tracking errors should adjust the
timestep condition to guide action generation.

\section{Validation of Pseudo Tracking Errors}
\label{sec:pseudo_error_validation}

RRTC synthesizes pseudo tracking errors by applying temporal offsets to
demonstration trajectories,
$E^{\mathrm{tr}}_{t,\kappa}=S_t^{-1}S_{t+\kappa}$, where
$\kappa\sim\mathcal{U}\{0,1,\ldots,\kappa_{\max}\}$.
We set $\kappa_{\max}=4$ so that the temporal-offset pseudo error range better covers the tracking error observed during robot execution.

We empirically examine whether pseudo tracking error covers the distribution of physical tracking errors using real-robot rollout data.
Following the setup in Appendix~\ref{app:real_tasks}, we collect four
Towel Pick-and-Place demonstrations with a UMI handheld gripper and replay
each trajectory on a Universal Robots UR7e arm~\citep{universal2025technical} under four controller gains,
$\{100,200,300,400\}$, thereby inducing diverse tracking-error distributions.
For each replay, we record the commanded and reached end-effector poses,
resulting in 16 replay trajectories.

\begin{figure}[t]
    \centering
    \includegraphics[width=\linewidth]
    {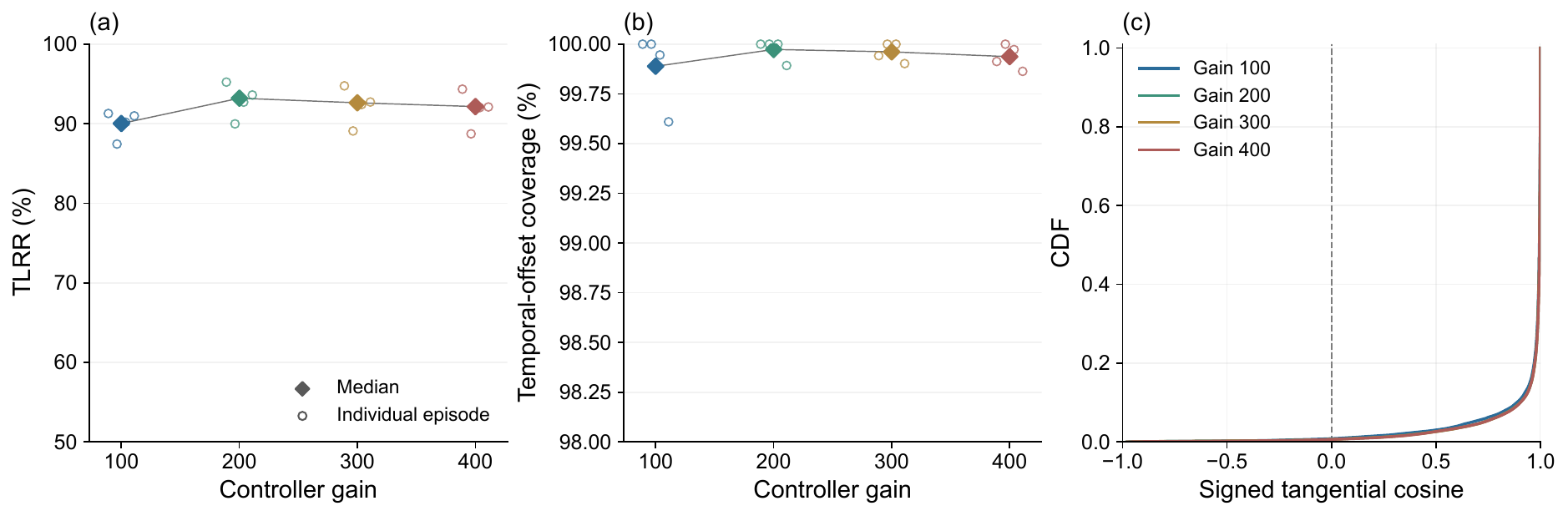}
    \caption{
    \textbf{Validation of pseudo tracking errors across controller
    gains.}
    (a) Median Temporal-Lag Residual Reduction (TLRR).
    (b) Fraction of fitted physical lags covered by the temporal-offset
    range used during training.
    (c) Empirical CDFs of the signed tangential tracking-error ratio.
    }
    \label{fig:gain_core_metrics_with_tangent}
\end{figure}

Let $T_t^{\mathrm{cmd}},T_t^{\mathrm{real}}\in SE(3)$ denote the commanded
and reached end-effector poses at replay sample $t$.
During replay, robot commands are streamed at approximately 500~Hz,
corresponding to a control interval of about 2~ms.
The commanded and reached poses are time-aligned before computing the
tracking error,
\begin{equation}
    E_t^{\mathrm{real}}
    =
    \left(T_t^{\mathrm{real}}\right)^{-1}
    T_t^{\mathrm{cmd}}.
\end{equation}

\paragraph{Tracking Error Explained by Training Offsets.}
We first examine whether the translational tracking errors observed during
physical replay can be approximated by the temporal offsets used during RRTC
training. Because the demonstration trajectories are recorded at nonuniform
time intervals, while robot commands during replay are streamed at
approximately $f_{\mathrm{ctrl}}=500$~Hz, the same training offset $\kappa$
corresponds to different physical durations along the trajectory.

Let $\tau_i^{\mathrm{demo}}$ denote the timestamp of the $i$-th demonstration
sample, and let $i(t)$ denote the demonstration sample corresponding to replay
step $t$. The physical duration represented by a training offset $\kappa$ is
\begin{equation}
\Delta_{\kappa,t}
=
\tau_{i(t)}^{\mathrm{demo}}
-
\tau_{i(t)-\kappa}^{\mathrm{demo}},
\label{eq:pseudo_error_time_offset}
\end{equation}
which corresponds to
\begin{equation}
j_{\kappa,t}
=
\operatorname{round}
\left(
f_{\mathrm{ctrl}}\Delta_{\kappa,t}
\right)
\label{eq:pseudo_error_replay_offset}
\end{equation}
replay control steps. For
$\kappa\in\{0,1,2,3,4\}$, the median physical durations are approximately
$0$, $66.5$, $132.4$, $167.1$, and $233.5$~ms, respectively.

We next compare the tracking error measured during real-robot replay with the
error induced by these temporal offsets. For an end-effector pose
$T\in SE(3)$, let $\operatorname{trans}(T)\in\mathbb{R}^3$ denote its
translation component. We define
\begin{equation}
\mathbf p_t^{\mathrm{cmd}}
=
\operatorname{trans}
\left(
T_t^{\mathrm{cmd}}
\right),
\qquad
\mathbf p_t^{\mathrm{real}}
=
\operatorname{trans}
\left(
T_t^{\mathrm{real}}
\right),
\end{equation}
where $\mathbf p_t^{\mathrm{cmd}}$ and $\mathbf p_t^{\mathrm{real}}$ are the
commanded and reached end-effector positions at replay step $t$.

The measured translational tracking-error vector is
\begin{equation}
\mathbf e_t^{\mathrm{real}}
=
\mathbf p_t^{\mathrm{cmd}}
-
\mathbf p_t^{\mathrm{real}},
\label{eq:real_translation_error}
\end{equation}
with magnitude
\begin{equation}
d_t^{\mathrm{real}}
=
\left\|
\mathbf e_t^{\mathrm{real}}
\right\|_2.
\label{eq:real_translation_error_magnitude}
\end{equation}

For a training offset $\kappa$, we define the corresponding pseudo
tracking-error vector on the replay trajectory as
\begin{equation}
\mathbf e_{t,\kappa}^{\mathrm{pseudo}}
=
\mathbf p_t^{\mathrm{cmd}}
-
\mathbf p_{t-j_{\kappa,t}}^{\mathrm{cmd}}.
\label{eq:pseudo_translation_error}
\end{equation}
This vector represents the translational deviation that would arise if the
robot lagged behind the commanded trajectory by the physical duration
associated with $\kappa$.

For each replay step, we find the training offset whose pseudo tracking error
is closest to the measured tracking error:
\begin{equation}
\kappa_t^\star
=
\operatorname*{arg\,min}_{\kappa\in\{0,\ldots,\kappa_{\max}\}}
\left\|
\mathbf e_t^{\mathrm{real}}
-
\mathbf e_{t,\kappa}^{\mathrm{pseudo}}
\right\|_2 .
\label{eq:best_pseudo_offset}
\end{equation}
The remaining translational error after accounting for this temporal offset is
\begin{equation}
d_t^{\mathrm{res}}
=
\left\|
\mathbf e_t^{\mathrm{real}}
-
\mathbf e_{t,\kappa_t^\star}^{\mathrm{pseudo}}
\right\|_2 .
\label{eq:pseudo_error_residual}
\end{equation}

We quantify how much the temporal-offset approximation reduces the measured
tracking error using the \emph{Temporal-Lag Residual Reduction} (TLRR):
\begin{equation}
\mathrm{TLRR}_t
=
1-
\frac{d_t^{\mathrm{res}}}
{\max(d_t^{\mathrm{real}},\epsilon)},
\label{eq:tlrr}
\end{equation}
where $\epsilon$ is a small constant used to avoid numerical instability for
near-zero tracking errors. A TLRR of $1$ indicates that the measured
translational tracking error is fully explained by one of the temporal
offsets, while a value of $0$ indicates no reduction in residual error.

Across all replay trajectories, the median measured translational error is
$7.67$~mm and the median residual after temporal-offset matching is
$0.45$~mm. The median per-sample TLRR is $91.8\%$. The corresponding median
TLRR values are $89.9\%$, $93.3\%$, $92.6\%$, and $92.1\%$ for controller
gains $100$, $200$, $300$, and $400$, respectively, as shown in
Figure~\ref{fig:gain_core_metrics_with_tangent}(a). These results show that
short temporal offsets explain a large fraction of the translational tracking
error across the evaluated controller settings, supporting their use as a
robot-free approximation of lag-dominated execution errors.

\paragraph{Coverage of the Training Offset Range.}
We next examine whether the temporal-offset range used during training is
sufficient to cover the physical execution lags observed during robot replay.

For each replay sample, we first estimate its physical lag without restricting
the search to the offsets used during training. Specifically, we search over a
wider replay window and find the command that best matches the reached
end-effector position:
\begin{equation}
j_t^\star
=
\operatorname*{arg\,min}_{j\in\mathcal J}
\left\|
\mathbf p_t^{\mathrm{real}}
-
\mathbf p_{t-j}^{\mathrm{cmd}}
\right\|_2,
\end{equation}
where $\mathcal J$ denotes the wider search window. Since $j_t^\star$ is
measured in approximately 500-Hz replay control steps, whereas the training
offset $\kappa$ is measured in demonstration steps with nonuniform timestamps,
we compare them in physical time. The estimated replay lag is
\begin{equation}
\ell_t
=
\tau_t^{\mathrm{rep}}
-
\tau_{t-j_t^\star}^{\mathrm{rep}},
\end{equation}
where $\tau_t^{\mathrm{rep}}$ denotes the replay timestamp. Thus, $\ell_t$
measures the temporal delay between the reached robot motion and its
best-matching point on the commanded trajectory.

During training, pseudo tracking errors are synthesized using
$\kappa\in\{0,\ldots,\kappa_{\max}\}$ with $\kappa_{\max}=4$. Because the
demonstration sampling intervals are nonuniform, the maximum physical duration
represented by this offset depends on the local trajectory phase:
\begin{equation}
\Delta_{\max,t}^{\mathrm{train}}
=
\tau_{i(t)}^{\mathrm{demo}}
-
\tau_{i(t)-\kappa_{\max}}^{\mathrm{demo}},
\end{equation}
where $i(t)$ denotes the demonstration sample corresponding to replay step
$t$. Across the analyzed samples, the median value of
$\Delta_{\max,t}^{\mathrm{train}}$ is approximately $233.5$~ms.

We define the empirical \emph{Temporal-Offset Coverage} as
\begin{equation}
\widehat C_{\kappa_{\max}}
=
\frac{1}{N}
\sum_{t=1}^{N}
\mathbf{1}
\left[
\ell_t
\le
\Delta_{\max,t}^{\mathrm{train}}
\right].
\end{equation}
This metric measures the fraction of estimated physical execution lags that
fall within the temporal range represented by the training offsets. Across all
replay samples, the coverage is $99.8\%$, with gain-specific values of
$99.6\%$, $99.9\%$, $99.9\%$, and $99.8\%$ for controller gains
$100$, $200$, $300$, and $400$, respectively, as shown in
Figure~\ref{fig:gain_core_metrics_with_tangent}(b). These results indicate
that the temporal range represented by $\kappa_{\max}=4$ covers nearly all
execution lags observed under the evaluated controller settings.

\paragraph{Alignment with the Motion Direction.}
We further examine whether the translational tracking error is aligned with
the local direction of the commanded trajectory, as expected under a
temporal-lag interpretation. Let
\begin{equation}
    \mathbf e_t^{\mathrm{real}}
    =
    \mathbf p_t^{\mathrm{cmd}}
    -
    \mathbf p_t^{\mathrm{real}}
\end{equation}
denote the measured translational tracking-error vector, and let
\begin{equation}
    \mathbf u_t
    =
    \frac{\mathbf v_t^{\mathrm{cmd}}}
         {\|\mathbf v_t^{\mathrm{cmd}}\|_2}
\end{equation}
denote the unit tangent of the commanded trajectory at replay step $t$.
We define the \emph{signed tangential cosine} as
\begin{equation}
    \gamma_t
    =
    \frac{
        (\mathbf e_t^{\mathrm{real}})^\top \mathbf u_t
    }{
        \|\mathbf e_t^{\mathrm{real}}\|_2
    }.
\end{equation}
Since $\mathbf u_t$ is a unit vector, $\gamma_t\in[-1,1]$ measures the signed
alignment between the tracking error and the local trajectory direction.
A value close to $+1$ indicates that the realized pose trails the commanded
pose along the direction of motion, as expected under execution lag, whereas
a negative value indicates an error pointing against the motion direction.

We exclude samples with commanded speed below $5$~mm/s or translational
tracking error below $0.1$~mm, for which the motion or error direction is
poorly defined. Across all valid samples, the median signed tangential cosine
is $0.994$. Moreover, $99.2\%$ of the samples satisfy $\gamma_t>0$, whereas
only $0.8\%$ have $\gamma_t<0$. As shown in
Figure~\ref{fig:gain_core_metrics_with_tangent}(c), the distributions remain
concentrated near $+1$ across all controller gains. These results show that
the observed translational tracking errors are predominantly aligned with the
motion direction expected under execution lag, further supporting temporal
offsets as a proxy for lag-dominated execution errors.

\paragraph{Rotational Tracking Error.}
We further examine whether temporal offsets also explain the rotational
component of physical tracking error. Using the geodesic distance on
$SO(3)$, we define the rotational residual reduction analogously to TLRR.
Across all samples, temporal-offset matching reduces the
median rotational error from $0.540^\circ$ to $0.091^\circ$, with a median
rotational residual reduction of $82.2\%$. The corresponding values remain
stable across controller gains, ranging from $79.3\%$ to $83.8\%$.
These results indicate that the rotational component
of the observed tracking error also exhibits a strong temporal-lag structure.

\section{Evaluation Details}

\subsection{Evaluation Metrics}
\label{app:evaluation_metrics}

We provide the detailed definitions of the evaluation metrics used in our experiments.

\paragraph{Success Rate (SR).}
Given $N$ evaluation rollouts, we compute the success rate as
\begin{equation}
    \mathrm{SR}
    =
    \frac{1}{N}\sum_{i=1}^{N} S_i,
\end{equation}
where $S_i\in\{0,1\}$ indicates whether rollout $i$ successfully completes the task.

\paragraph{Throughput-with-Regret (TPR).}
Following~\citep{arachchige2025sail}, we use TPR in simulation to jointly measure task success and execution efficiency:
\begin{equation}
    \mathrm{TPR}
    =
    \frac{1}{N}
    \sum_{i=1}^{N}
    \left(
        \frac{S_i}{t_i}
        -
        \frac{1-S_i}{t^{\max}}
    \right),
\end{equation}
where $t_i$ is the execution time of rollout $i$, and $t^{\max}$ is the maximum allowed rollout duration. For all simulation tasks, we set $t^{\max}=20\,\mathrm{s}$.
A successful rollout receives a reward inversely proportional to its completion time, whereas a failed rollout receives a fixed penalty of $-1/t^{\max}$.
TPR therefore captures the trade-off between task reliability and execution efficiency, with higher values indicating better overall performance.

\paragraph{Completion Time (Time).}
For real-world experiments, we report the average completion time over successful rollouts as a direct measure of physical execution efficiency:
\begin{equation}
    \mathrm{Time}
    =
    \frac{1}{N_{\mathrm{succ}}}
    \sum_{i:S_i=1} t_i,
\end{equation}
where $N_{\mathrm{succ}}=\sum_{i=1}^{N} S_i$ denotes the number of successful rollouts.
Failed rollouts are excluded from this metric and are instead reflected by the success rate.
A lower completion time indicates faster task execution.

\paragraph{Log Dimensionless Jerk (LDLJ).}
We use LDLJ~\citep{balasubramanian2011robust} to quantify the smoothness of the reached end-effector motion. Let $v(t)$ denote the translational speed of the end effector over a rollout of duration $T$, and let
\begin{equation}
    v_{\mathrm{peak}}
    =
    \max_{t\in[0,T]} v(t).
\end{equation}
The dimensionless jerk (DLJ) and its logarithmic form are computed as
\begin{equation}
    \mathrm{DLJ}
    =
    -\frac{T^3}{v_{\mathrm{peak}}^2}
    \int_0^T
    \left|
        \frac{d^2 v(t)}{dt^2}
    \right|^2
    dt,
\end{equation}
\begin{equation}
    \mathrm{LDLJ}
    =
    -\ln\left|\mathrm{DLJ}\right|.
\end{equation}
The normalization reduces the dependence of the jerk measure on movement duration and speed, and a higher LDLJ corresponds to smoother motion.

For discrete trajectories, we obtain $v(t)$ from consecutive reached end-effector positions, approximate its derivatives using finite differences, and numerically integrate the squared derivative over the rollout. We report the mean LDLJ across evaluation rollouts.

\subsection{Baseline Details}
\label{app:baseline_details}

We provide additional details of the baselines used in our experiments.
All baselines use the same policy backbone, training data, and execution
settings as RRTC for a fair comparison.

\paragraph{Naive Asynchronous Execution (Naive Async).}
Naive Async directly deploys the underlying policy in an asynchronous manner.
While the current action chunk is being executed, the next chunk is generated
from the latest observation and is switched in once the current chunk reaches
its execution horizon. No explicit mechanism is introduced to align consecutive
chunks or enforce consistency at handover. We instantiate this baseline with
Diffusion Policy in simulation and $\pi_{0.5}$ in the real-robot experiments.
Because each newly generated relative-action chunk is anchored at the robot's
current reached pose, controller tracking errors can shift the absolute targets
of the new chunk relative to those planned by the preceding chunk. Naive Async
does not explicitly correct this mismatch, and therefore directly exposes the
execution to tracking-error-induced cross-chunk discontinuities.

\paragraph{Temporal Ensemble.}
Temporal Ensemble~\citep{zhao2023learning} combines overlapping predictions
from consecutive chunks using temporally varying weights, 
such that the contribution gradually shifts from the previous chunk to the
new chunk over the overlapping region. In our implementation, the overlapping predictions are first
transformed into the same absolute-action space and then averaged to obtain
the executed command. 
 While this interpolation can reduce abrupt changes at chunk
boundaries, it does not guarantee that the interpolated actions remain on a
valid trajectory when consecutive chunks represent different motion modes.
As pointed out by RTC~\citep{black2025real}, averaging between two
individually valid but divergent trajectories can produce poor intermediate
actions. 

\paragraph{Training-Time Real-Time Chunking (TT-RTC).}
TT-RTC~\citep{black2025training} improves real-time chunk execution by
conditioning the generation of a new action chunk on a prefix inherited from
the preceding chunk. We adapt TT-RTC to our relative-action setting as follows.

During training, we directly use the relative-action demonstration trajectories
without introducing pseudo tracking errors. For each training chunk, an initial
segment of the demonstrated actions is used as the clean prefix and kept fixed
during generation, while the remaining actions are learned as the continuation.

At inference time, when a new chunk is generated at time $t$, we construct its
prefix from the overlapping portion of the preceding chunk. Specifically, we
take the pose planned by the preceding chunk at time $t$ as the reference and
express its subsequent overlapping trajectory relative to this planned pose.
Using the notation in Section~\ref{sec:tracking_error_rtc}, the TT-RTC prefix is therefore
constructed from
\begin{equation}
    R_{t-h,t\rightarrow\tau}
    =
    X_{t-h,t}^{-1}X_{t-h,\tau},
\end{equation}
for the overlapping steps $\tau$. This prefix is then preserved during the
generation of the new chunk.

The key limitation is that the reference pose $X_{t-h,t}$ is the pose
\emph{planned} by the preceding chunk, whereas the new relative-action chunk is
actually anchored at the robot's reached pose $C_t$. When tracking error is
present, $C_t \neq X_{t-h,t}$, and directly using
$R_{t-h,t\rightarrow\tau}$ as the new relative-action prefix no longer
preserves the same absolute targets. TT-RTC therefore handles prefix
consistency, but does not explicitly correct the tracking-error-induced shift
of the relative-action anchor.

In the corresponding ablation, we additionally equip TT-RTC with our
re-anchoring operation while keeping the remaining TT-RTC training procedure
unchanged. At inference time, instead of expressing the overlapping trajectory
relative to the previously planned pose $X_{t-h,t}$, we use the reached robot
pose $C_t$ as the new anchor:
\begin{equation}
    A_{t,\tau}
    =
    C_t^{-1}X_{t-h,\tau}.
\end{equation}
The resulting prefix therefore preserves the same absolute targets planned by
the preceding chunk, while expressing them relative to the robot's reached
pose at the current chunk boundary. Since this variant already incorporates
re-anchoring, its comparison with the full RRTC isolates the additional
benefits of the remaining RRTC components, including tracking-error injection
and pseudo-error training.

\paragraph{REMAC.}
REMAC~\citep{wang2026real} addresses both inter-chunk discontinuity and
intra-chunk inconsistency during asynchronous execution. It fine-tunes a
pretrained policy using masked action chunking, where partially observed action
chunks are used to train the policy to generate corrective continuations under
execution mismatch. At inference time, the available prefix is preserved while
the remaining actions are generated.

We adapt REMAC to the relative-action setting using the same action-coordinate
construction as TT-RTC described above. In the main experiments, the overlapping
prefix is therefore expressed relative to the pose planned by the preceding
chunk at the current time step, without explicitly accounting for the
discrepancy between that planned pose and the reached pose. Consequently,
controller tracking errors can still induce a shift in the absolute targets
represented by the preserved prefix.

For the corresponding ablation, we additionally equip REMAC with the same
re-anchoring operation described above for TT-RTC, while keeping the REMAC
training and generation procedures otherwise unchanged. The overlapping prefix
is therefore re-expressed relative to the reached robot pose before being used
for generation. This removes the tracking-error-induced anchor mismatch and
allows us to evaluate the additional benefit of re-anchoring within the REMAC
framework.

\section{Details of Simulation Evaluation}
\subsection{Task Descriptions}
\label{sec:sim_task_details}

\begin{figure}[h]
    \centering
    \includegraphics[width=0.9\linewidth]{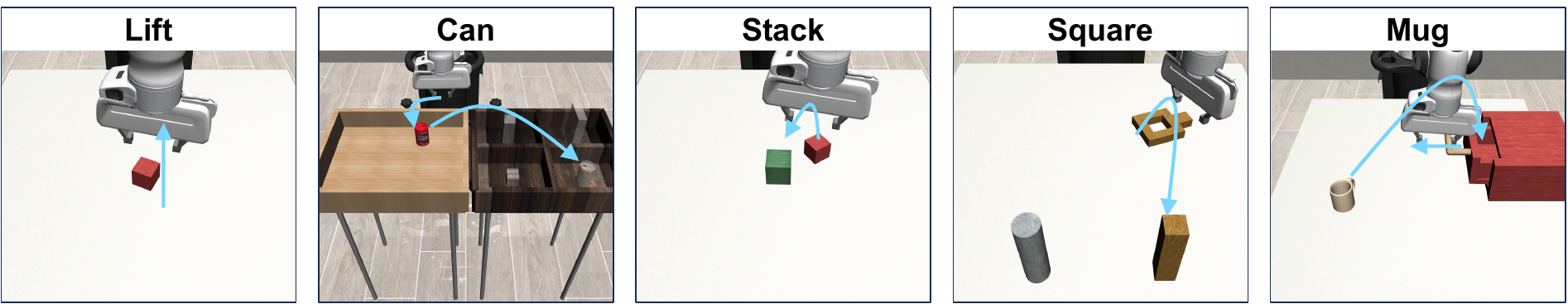}
\caption{\textbf{Simulation tasks used in the evaluation:} Lift, Can, Stack, Square, and Mug.}
    \label{fig:exp_sim}
\end{figure}

We evaluate RRTC on Robomimic~\citep{mandlekar2021matters}
and MimicGen~\citep{mandlekar2023mimicgen} benchmarks across five manipulation tasks: Lift, Can, Stack, Square, and Mug, as shown in Figure~\ref{fig:exp_sim}. The first three tasks: Lift, Can, and Stack are relatively simple because they involve short-horizon pick-and-place behaviors with comparatively loose spatial constraints. Square and Mug are more challenging: Square requires precise position and orientation alignment during insertion, while Mug involves a longer sequence of interactions with both a movable object and an articulated drawer. 

\paragraph{Lift.}
The robot is required to approach a cube on the tabletop, grasp it, and lift it vertically. At the beginning of each rollout, the cube pose is randomized within a predefined placement region. A rollout is considered successful if the cube is raised at least 4 cm above the tabletop. This short-horizon task primarily evaluates whether the policy can generate a reliable grasp and maintain stable control during lifting.

\paragraph{Can.}
The robot is required to grasp a can from the tabletop, transport it to its designated bin, and release it. The initial can pose is randomized across rollouts. A rollout is considered successful if the can is placed inside the correct bin and the gripper releases and moves away from it. Compared with Lift, this task additionally requires coordinated transport and placement, but its target region remains relatively large and tolerant to small execution errors.

\paragraph{Stack.}
The robot is required to grasp one cube, lift it, align it above a second cube, place it on top, and release it. The initial poses of both cubes are randomized. A rollout is considered successful if the upper cube is supported by and remains in contact with the lower cube after being released by the gripper. This task contains more manipulation stages than Lift and Can, but the placement target is still relatively broad compared with precision-insertion tasks.

\paragraph{Square.}
The robot is required to grasp a square nut, transport it to the corresponding square peg, align the nut opening with the peg, and insert it. The initial pose of the nut is randomized across rollouts. A rollout is considered successful if the nut is properly placed around the target peg and the gripper has released and moved away from it. This task is substantially more difficult because successful insertion requires accurate control of both end-effector position and orientation. Small tracking errors, trajectory discontinuities, or rotational misalignment can cause the nut to collide with or miss the peg.

\paragraph{Mug.}
The robot is required to open a drawer, grasp a mug from the tabletop, transport it into the drawer, release it in an upright configuration, and close the drawer. The initial mug pose is randomized across rollouts. A rollout is considered successful if the mug remains upright and in contact with the bottom of the drawer while the drawer is fully closed. This is the longest-horizon task in the benchmark: it combines multiple consecutive manipulation stages, constrained-space placement, precise object-orientation control, and interaction with an articulated object. As a result, errors can accumulate across action-chunk transitions and failures in any intermediate subtask can prevent overall success.

\subsection{Simulation Execution Settings}
\label{sec:sim_execution_details}

\paragraph{Policy and Action Configuration.}
We use Diffusion Policy~\citep{chi2025diffusion} as the policy backbone for all
simulation experiments.
To construct the relative-action setting, we convert the demonstrated
end-effector trajectories into chunk-wise relative-action representations,
where each action chunk is expressed with respect to the end-effector pose at
the beginning of the chunk.
Across all tasks and methods, we use a prediction horizon of $H=32$ and an
execution horizon of $h=8$.
For RRTC, the prefix horizon is set to $L_p=4$, and the maximum temporal offset
used for pseudo tracking-error training is set to $\kappa_{\max}=4$.
The demonstrations are collected at a base control frequency of
  $20\,\mathrm{Hz}$. 
  

  The inference delay $d$ denotes the number of old-chunk actions executed while
  a new chunk is generated and therefore corresponds to a physical latency of
  $\tau_d=d/f_c$; for example, $d=4$ corresponds to $200\,\mathrm{ms}$ at the
  nominal $20\,\mathrm{Hz}$ control rate. 

\paragraph{Training and Evaluation Protocol.}
Each policy is trained with two random seeds.
Each trained policy is evaluated over 100 rollouts
per seed, resulting in 200 rollouts per method and task.
All methods use the same task setup and controller configuration under each
evaluation condition.
For the controller-gain, execution-speed, and inference-delay sweeps, we use
the same trained policy and vary only the corresponding execution setting;
no policy is retrained for individual sweep settings.
Task success is determined using the criteria defined by the corresponding
Robomimic or MimicGen benchmark, as detailed in
Appendix~\ref{sec:sim_task_details}.

\paragraph{Execution-Speed Scaling.}
We evaluate execution speeds of $1\times$, $2\times$, and $3\times$ while
keeping the trained policy and low-level controller unchanged.
To realize a speedup factor $s$, we increase the simulation
  control frequency to $f_c=20s\,\mathrm{Hz}$ while preserving the discrete
  action sequence, such that each action is executed for $1/(20s)$ seconds. Thus, varying the execution speed changes the tracking dynamics experienced
during execution without changing the policy itself.

\paragraph{Inference Delay.}
Inference latency is a practical bottleneck for flow-based visuomotor
policies. To emulate different inference delays in simulation, we delay the
handover to the newly generated chunk by $d$ control steps: while inference is
assumed to be running, the controller continues executing actions from the
preceding chunk for an additional $d$ steps, and switches to the new chunk only
afterward. Thus, $d$ represents the number of control steps elapsed before a
new chunk becomes available, corresponding to a physical latency of
$\tau_d=d/f_c$, where $f_c$ is the control frequency. For example, $d=4$
corresponds to $200\,\mathrm{ms}$ at $20\,\mathrm{Hz}$. We use $d=4$ as the
default setting. Across all delay experiments, we use the same trained policy
and vary only this runtime delay.


\subsection{Controllers in Simulation}
\label{app:sim_tracking_error}

\subsubsection{Tracking Error Distribution of Different Controllers}
\label{app:tracking_error_distribution}

\input{tables/T_tracking_error_gain}

In simulation, we use fixed-impedance operational-space pose controllers
(\texttt{OSC\_POSE}) with different stiffness gains to evaluate RRTC under
diverse tracking-error distributions. We fix the damping ratio at $0.5$ and
vary the proportional gain $K_p$ over
$\{1500, 2000, 2500, 3000\}$. In \texttt{OSC\_POSE}, $K_p$ controls the
strength of the corrective operational-space force/torque applied in response
to pose error, and therefore affects how closely the robot tracks the commanded
end-effector trajectory.
For each task and gain setting, we replay each demonstration trajectory
100 times and record the resulting tracking errors. The corresponding
tracking-error distributions are summarized in
Table~\ref{tab:simulation_te_gain}.

The results show that different controller gains lead to distinct tracking-error distributions, and the effect is task-dependent rather than strictly monotonic. For example, Lift and Can achieve the lowest mean tracking errors at a gain of 2000, while Stack and Square perform best around 2500. Mug exhibits larger tracking errors overall, with mean errors ranging from $1.69$ to $2.17$ mm.

The differences are also reflected in the upper tail of the distributions. Across most tasks, the P90 tracking error varies noticeably with the controller gain, e.g., from $2.47$ mm to $1.61$ mm on Stack and from $2.02$ mm to $1.33$ mm on Square. These results confirm that varying the controller gain provides diverse and task-dependent tracking-error conditions for evaluating the robustness of RRTC.

\subsubsection{Controller Selection for Speed and Delay Experiments}
\label{app:controller_selection}


\input{tables/T_controller_speed_task}

For the execution-speed and inference-delay experiments, we select a
task-specific controller under the default setting of $1\times$ execution
speed and $200$\,ms inference delay. Specifically, for each task, we compute
the average SR across all evaluated methods under each controller gain and
select the gain with the highest average performance. Once selected, the
controller is kept fixed across all methods and all subsequent speed and
delay settings for that task. The selected controller gains for each task are highlighted in bold in Table~\ref{tab:controller_gain_avg_sr}.

\subsection{Detailed Simulation Results}


\subsubsection{Detailed Results under Different Execution Speeds}
\label{app:sim_results_speed}

\input{tables/T_speed_results_table_updated}

Table~\ref{tab:simulation_speed_results} reports the complete per-task results
under execution speeds of $1\times$, $2\times$, and $3\times$. For each task,
we keep the controller fixed to the task-specific configuration selected in
Appendix~\ref{app:controller_selection}, and use the same controller across all
methods and execution speeds.  We also fix the inference delay to
$d=4$ control steps for all speed settings.

Overall, RRTC maintains strong performance as the execution speed increases.
Averaged across the five tasks, RRTC achieves SRs of $90.3\%$, $88.8\%$, and
$83.8\%$ at $1\times$, $2\times$, and $3\times$, respectively, outperforming
the baselines at all three speeds. The corresponding TPR increases from
$0.182$ to $0.366$ and $0.516$ as execution accelerates, indicating that RRTC
can effectively convert faster execution into higher task throughput while
maintaining competitive success rates. RRTC also achieves the highest average
LDLJ at every speed, with the advantage becoming particularly clear at
$2\times$ and $3\times$.

At the task level, Lift and Stack remain relatively insensitive to increased
execution speed because their success rates are already close to saturation.
In contrast, Square and Mug become substantially more challenging as execution
accelerates. On Square, RRTC achieves SRs of $88.0\%$, $78.5\%$, and $67.0\%$
from $1\times$ to $3\times$, consistently outperforming the other methods.
Similarly, RRTC achieves the highest SR on Mug at all three speeds, including
$61.0\%$ at $3\times$. These results further show that the benefit of RRTC is
most evident on tasks where faster execution induces larger tracking errors
and makes cross-chunk consistency more critical.

\subsubsection{Detailed Results under Different Inference Delays}
\label{app:sim_results_delay}

\input{tables/T_delay_results_table_updated}

Table~\ref{tab:simulation_delay_results} reports the complete per-task results
under inference delays of $50$, $100$, and $200$\,ms. For each task, we keep
the execution speed fixed at $1\times$ and use the task-specific controller
selected in Appendix~\ref{app:controller_selection}. The same controller and
trained policy are used across all methods and delay settings, with only the
runtime inference delay varied.

Averaged across the five tasks, RRTC achieves the highest SR, TPR, and LDLJ at
all tested delays. Its average SR remains stable at $90.6\%$, $90.8\%$, and
$90.3\%$ for delays of $50$, $100$, and $200$\,ms, respectively. RRTC also
maintains the highest average TPR ($0.187$, $0.183$, and $0.182$) and LDLJ
($-15.46$, $-15.69$, and $-15.80$) across the three delay settings. In
contrast, the strongest baseline SR decreases from $88.5\%$ at $50$\,ms to
$86.7\%$ at $200$\,ms. These results indicate that RRTC is insensitive to the
particular inference-latency setting and remains effective as chunk generation
is delayed.

At the task level, the advantage is most pronounced on Square and Mug. At
$200$\,ms, RRTC achieves an SR of $88.0\%$ on Square, compared with $82.5\%$
for the strongest baseline, and $67.5\%$ on Mug, compared with $65.0\%$.
Similar trends are observed at shorter delays. On Lift and Stack, success rates
are already close to saturation for multiple methods, leaving less room for
improvement in SR. Although individual baselines occasionally perform better
on specific task--metric combinations, RRTC provides the strongest aggregate
performance across tasks throughout the full range of inference delays.

\subsubsection{Detailed Results of Ablation Study}
\label{app:sim_results_ablation}

\input{tables/T_simulation_ablation}

Table~\ref{tab:ablation_results} reports the complete per-task ablation
results. For each variant, we modify only the corresponding component while
keeping all other model, training, and execution settings unchanged.
Overall, the full RRTC model achieves the best performance across all three
metrics on every task.

\paragraph{Without Re-anchoring.}
To ablate re-anchoring, we directly use the overlapping relative actions from
the preceding chunk
$R_{t-h,t\rightarrow\tau}
= X_{t-h,t}^{-1}X_{t-h,\tau}$
as the prefix, without transforming them according to the current reached
anchor during inference. This variant therefore retains prefix conditioning but
does not compensate for the tracking-error-induced change of action anchor.
Removing re-anchoring causes the largest degradation among the component
ablations, reducing the average SR from $90.3\%$ to $85.3\%$ and LDLJ from
$-15.80$ to $-16.88$. The effect is especially pronounced on Mug, where SR
drops from $67.5\%$ to $53.5\%$. These results confirm that re-anchoring is
critical for preserving consistent absolute targets across consecutive chunks
when the reached pose deviates from the previously planned pose.

\paragraph{Without Prefix Conditioning.}
We still construct the re-anchored prefix but remove its
conditioning during action generation. Specifically, the prefix is no longer
kept fixed during denoising; instead, all action tokens are initialized from
noise and denoised jointly. This reduces the average SR to $87.0\%$ and TPR
to $0.170$. The degradation is particularly large on Square
($88.0\%\rightarrow80.5\%$) and Mug
($67.5\%\rightarrow62.0\%$). These results show that re-anchoring alone does
not enforce the corrected trajectory during generation; preserving the
re-anchored actions as a fixed prefix is important for transferring the
preceding chunk's trajectory constraint to the newly generated chunk.

\paragraph{Without Tracking-Error Injection.}
To isolate the effect of tracking-error conditioning, we disable the
tracking-error injection to the policy while retaining re-anchoring, prefix
conditioning, and pseudo-error training. Without this condition, the average
SR decreases from $90.3\%$ to $87.5\%$ and TPR from $0.182$ to $0.172$.
The degradation is again more visible on the more challenging tasks, with SR
dropping from $88.0\%$ to $83.0\%$ on Square and from $67.5\%$ to $63.5\%$
on Mug. This demonstrates that explicitly providing the current tracking error
helps the policy adapt the generated continuation to the reached execution
state.

\paragraph{Without Training with Pseudo Errors.}
For this ablation, we retain the tracking-error-conditioned policy architecture
but remove pseudo-error sampling during training. Instead of synthesizing
diverse tracking-error conditions from demonstration trajectories, the policy
is trained only with the identity tracking-error condition. At deployment, it
is evaluated under the same controller tracking errors as the full model.
Removing pseudo-error training reduces the average SR to $86.4\%$ and yields
the lowest average TPR of $0.168$. The degradation is particularly evident on
Square and Mug, while the SR on Can remains unchanged. This result highlights
the importance of exposing the policy to diverse tracking-error conditions
during training when deployment-time commanded--reached pose pairs are absent
from robot-free demonstrations.


\paragraph{Adding Re-anchoring to Baselines.}
We further equip TT-RTC and REMAC with the same re-anchoring operation while
keeping their original training and generation procedures otherwise unchanged.
TT-RTC + Re-anchoring reaches an average SR of $85.6\%$, TPR of $0.165$, and
LDLJ of $-16.98$, remaining below the full RRTC on all three metrics.
Similarly, REMAC + Re-anchoring reaches $84.2\%$ SR, $0.171$ TPR, and
$-16.31$ LDLJ. These results show that correcting the action anchor alone is
not sufficient to achieve the full benefit of RRTC. The policy must also be
trained to operate on the resulting re-anchored prefixes and explicitly account
for the current tracking error during action generation.

Furthermore, the \emph{w/o Tracking-Error Injection} variant provides a
complementary comparison that helps separate these effects. This variant can
be viewed as TT-RTC augmented with re-anchoring during both training and
inference. Compared with TT-RTC
with re-anchoring, this variant therefore additionally adapts the policy to
re-anchored prefix distributions during training. Nevertheless, removing
tracking-error injection still reduces the average SR from $90.3\%$ to
$87.5\%$. This shows that learning to generate from re-anchored prefixes alone
is not sufficient. The tracking-error injection module offers
additional information that helps the policy adapt to different tracking errors.

\section{Details of Real-World Evaluation}

\subsection{Task Descriptions}
\label{app:real_tasks}

\begin{figure}[h]
    \centering
    \includegraphics[width=0.9\linewidth]{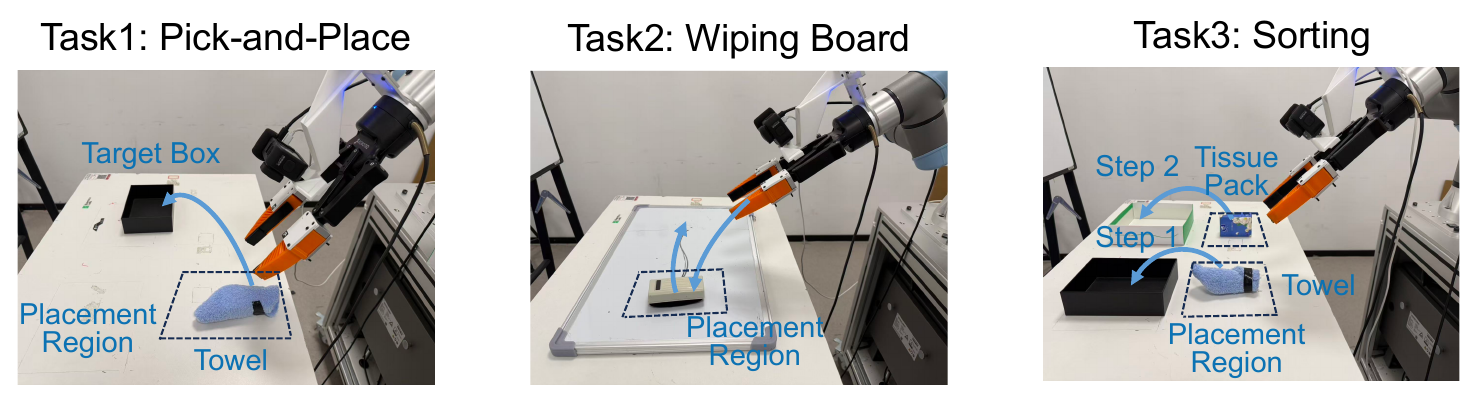}
\caption{
\textbf{Real-world task setups.}
(a) Towel Pick-and-Place: the towel is initialized within the indicated placement region and transferred to the target box.
(b) Board Wiping: the cleaning tool is initialized within the indicated region and used to wipe the marked line.
(c) Tabletop Sorting: the robot sequentially places the towel and tissue pack into their corresponding target boxes.
}
    \label{fig:fig_real_task_appendix}
    \vspace{-1em}
\end{figure}

We evaluate RRTC on three real-world manipulation tasks with complementary
execution characteristics. For each task, we collect 100 robot-free
demonstration episodes and evaluate each method over 30 physical-robot
rollouts. Across methods, we use the same task setup and randomization
protocol. 
Execution time is measured from the issuance of the first robot command until
the task success criterion is first satisfied.
A human evaluator terminates the rollout once the predefined success condition
is met.
Failed rollouts continue until the task-specific maximum duration; they are
counted when computing SR but excluded from the average completion time.

\paragraph{Towel Pick-and-Place.}
The robot is required to grasp a towel from the tabletop, transport it to a
designated target box, and release it.
This task involves deformable-object manipulation, for which the changing
object geometry introduces additional spatial and temporal
complexity~\citep{lin2022planning}. In our setting, the towel shape may vary
across episodes.
At the beginning of each rollout, the towel position and orientation are
randomized within a placement region, as shown in Figure~\ref{fig:fig_real_task_appendix}(a).
A rollout is considered successful if the robot successfully grasps the towel,
transports it to the target region, and releases it such that the towel remains
within the box.
This task primarily evaluates whether the policy can maintain reliable and
smooth execution while manipulating a deformable object. 
The maximum rollout duration is 20\,s. Typical failure modes include missed grasps caused by abrupt motion around chunk handovers, and inaccurate placement that leaves the towel outside the target box.

\paragraph{Board Wiping.}
The robot is required to wipe a marked line on a whiteboard using a cleaning
tool held by the gripper.
Successful execution requires the end effector to establish and maintain
contact with the board throughout the wiping motion.
Contact-rich manipulation
is particularly sensitive to pose uncertainty and controller
feedback~\citep{ranjbar2021residual}. Accordingly, abrupt changes in the
commanded trajectory can disrupt contact and reduce wiping effectiveness. The initial tool placement is randomized, as shown in Figure~\ref{fig:fig_real_task_appendix}(b).
A rollout is considered successful if the marked line is wiped clean.
This contact-rich task places stronger demands on motion continuity, as abrupt
changes in the commanded trajectory can disrupt contact and reduce wiping
effectiveness.
The maximum rollout duration is 20\,s. Typical failure modes include failure to grasp the cleaning tool and loss of contact with the board during wiping, often following abrupt motion or jitter around chunk transitions.

\paragraph{Tabletop Sorting.}
The robot is required to sequentially pick up two objects, a towel and a tissue
pack, from the table and place them into their corresponding target boxes, as
shown in Figure~\ref{fig:fig_real_task_appendix}(c).
The initial positions of the objects are randomized.
The task consists of multiple consecutive manipulation stages. Coordinating
the transitions between such stages is a central challenge in long-horizon
manipulation~\citep{chen2023sequential}, placing greater
demands on both action continuity and execution reliability.
A rollout is considered successful if both objects are placed into their
corresponding target boxes.
This task evaluates real-time execution over a longer horizon with more
action-chunk transitions.
The maximum rollout duration is 50\,s. Typical failure modes include missed grasps and abrupt motion that drives the end effector into unseen, out-of-distribution states, from which the policy may fail to recover.

\subsection{Detailed Setups}

We use $\pi_{0.5}$ as the real-robot policy backbone with a single valid
wrist-camera input and an action horizon of $H=32$. For each task, we first
adapt the pretrained $\pi_{0.5}$ checkpoint to obtain a task-specific Vanilla
policy. The vision-language backbone is frozen, while the complete action
expert and the action- and timestep-projection layers are fine-tuned for 10000
steps using AdamW~\citep{loshchilov2017decoupled} and a cosine learning-rate schedule~\citep{loshchilov2016sgdr} from
$5 \times 10^{-6}$ to $5 \times 10^{-7}$.

All baselines and RRTC are initialized from the same Vanilla checkpoint,
fine-tuned for 2,000 steps, and trained using the same demonstrations,
optimizer, learning-rate schedule, and adaptation budget. We use a prediction
horizon of $H=32$ and an execution horizon of $h=8$, while limiting the
temporal offset used for RRTC training to $\kappa_{\max}=4$.

The policy operates at 30 Hz, corresponding to a control interval of
$\Delta t=33.3$ ms. End-to-end policy inference takes approximately
68--75 ms, while communication introduces an additional latency of
approximately 112--180 ms, resulting in a total system latency of
180--255 ms. This latency corresponds to a delay of $d=5$--$8$ control
steps; therefore, for TT-RTC and RRTC, we set the maximum action-prefix
length $L_p^{max}=8$ to accommodate the worst-case delay.

For low-level Cartesian control, we use the \texttt{servoL} controller
provided by the UR robot, with \texttt{gain}=400, a control period of
$2$\,ms, and \texttt{lookahead\_time}=0.1\,s. To evaluate tracking
accuracy, we replay each task demonstration at its original execution
speed and record the translational and rotational tracking errors at
every control step. We aggregate the recorded
errors across all replayed demonstrations and tasks. The resulting
translational tracking error is $10.14 \pm 5.44$\,mm, and the rotational
tracking error is $0.822 \pm 0.478^{\circ}$, where the values denote the
mean and standard deviation.

%% file: tables/T_tracking_error_gain.tex
\begin{table}[h]
    \centering
    \caption{
    Tracking error (mm) under different controller gains in simulation.
    }
    \label{tab:simulation_te_gain}
    \scriptsize
    \setlength{\tabcolsep}{5pt}
    \renewcommand{\arraystretch}{1.08}
    \begin{tabular}{c|ccc|ccc|ccc|ccc|ccc}
        \toprule
        \multirow{2}{*}{\textbf{Gain}}
        & \multicolumn{3}{c|}{\textbf{Lift}}
        & \multicolumn{3}{c|}{\textbf{Can}}
        & \multicolumn{3}{c|}{\textbf{Stack}}
        & \multicolumn{3}{c|}{\textbf{Square}}
        & \multicolumn{3}{c}{\textbf{Mug}} \\
        & Mean & P50 & P90
        & Mean & P50 & P90
        & Mean & P50 & P90
        & Mean & P50 & P90
        & Mean & P50 & P90 \\
        \midrule
        1500
        & 0.81 & 0.54 & 1.62
        & 0.91 & 0.70 & 1.88
        & 1.32 & 1.11 & 2.47
        & 1.03 & 0.72 & 2.02
        & 2.17 & 1.01 & 2.64 \\

        2000
        & 0.64 & 0.50 & 1.07
        & 0.74 & 0.62 & 1.35
        & 0.98 & 0.85 & 1.78
        & 0.73 & 0.55 & 1.43
        & 1.88 & 0.76 & 1.97 \\

        2500
        & 0.71 & 0.65 & 1.08
        & 0.91 & 0.90 & 1.46
        & 0.92 & 0.83 & 1.61
        & 0.72 & 0.58 & 1.33
        & 1.72 & 0.75 & 1.70 \\

        3000
        & 0.80 & 0.76 & 1.26
        & 1.07 & 1.11 & 1.73
        & 0.95 & 0.87 & 1.65
        & 0.76 & 0.62 & 1.44
        & 1.69 & 0.79 & 1.70 \\
        \bottomrule
    \end{tabular}
\end{table}

%% file: tables/T_controller_speed_task.tex







\begin{table}[h]
\centering
\caption{
Average success rate (\%) across the five methods, including Temporal
Ensemble, under different controller gains. For each task, the best
controller gain is shown in \textbf{bold}.
}
\label{tab:controller_gain_avg_sr}

\small
\setlength{\tabcolsep}{7pt}
\renewcommand{\arraystretch}{1.08}

\begin{tabular}{lcccc}
\toprule
\textbf{Task}
& \textbf{1500}
& \textbf{2000}
& \textbf{2500}
& \textbf{3000} \\
\midrule
Lift
& 97.9
& 98.1
& 98.4
& \textbf{98.5} \\

Can
& 94.8
& \textbf{94.9}
& 94.5
& 94.3 \\

Stack
& 99.4
& \textbf{99.8}
& 99.5
& 99.1 \\

Square
& 80.6
& 80.5
& \textbf{81.1}
& 80.9 \\

Mug
& 55.8
& 58.8
& \textbf{60.9}
& 59.5 \\

\bottomrule
\end{tabular}
\end{table}

%% file: tables/T_speed_results_table_updated.tex
\begin{table*}[t]
\centering
\caption{
Simulation results on five tasks under different execution speeds.
We report success rate (\textbf{SR}, \%), throughput-with-regret
(\textbf{TPR}), and log dimensionless jerk (\textbf{LDLJ}).
Higher is better for all metrics. Best and second-best results under
each task and execution speed are shown in \textbf{bold} and
\underline{underlined}, respectively.
}
\label{tab:simulation_speed_results}

\scriptsize
\setlength{\tabcolsep}{3.2pt}
\renewcommand{\arraystretch}{1.05}

\resizebox{\textwidth}{!}{
\begin{tabular}{
cc
ccc
ccc
ccc
ccc
ccc
}
\toprule
&
&
\multicolumn{3}{c}{\textbf{Naive Async}}
&
\multicolumn{3}{c}{\textbf{Temporal Ensemble}}
&
\multicolumn{3}{c}{\textbf{TT-RTC}}
&
\multicolumn{3}{c}{\textbf{REMAC}}
&
\multicolumn{3}{c}{\textbf{RRTC(Ours)}} \\
\cmidrule(lr){3-5}
\cmidrule(lr){6-8}
\cmidrule(lr){9-11}
\cmidrule(lr){12-14}
\cmidrule(lr){15-17}

\textbf{Task}
&
\textbf{Speed}
&
\textbf{SR$\uparrow$}
& \textbf{TPR$\uparrow$}
& \textbf{LDLJ$\uparrow$}
&
\textbf{SR$\uparrow$}
& \textbf{TPR$\uparrow$}
& \textbf{LDLJ$\uparrow$}
&
\textbf{SR$\uparrow$}
& \textbf{TPR$\uparrow$}
& \textbf{LDLJ$\uparrow$}
&
\textbf{SR$\uparrow$}
& \textbf{TPR$\uparrow$}
& \textbf{LDLJ$\uparrow$}
&
\textbf{SR$\uparrow$}
& \textbf{TPR$\uparrow$}
& \textbf{LDLJ$\uparrow$} \\
\midrule

\multirow{3}{*}{\textbf{Lift}}
& $1\times$
& 98.0 & \underline{0.395} & -12.63
& 98.0 & 0.386 & \underline{-12.62}
& \underline{98.5} & 0.367 & -13.97
& \textbf{99.0} & 0.394 & \textbf{-12.56}
& \textbf{99.0} & \textbf{0.401} & \textbf{-12.56} \\

& $2\times$
& \textbf{100.0} & \underline{0.824} & -11.60
& \underline{99.5} & 0.792 & -12.34
& \textbf{100.0} & 0.757 & -12.88
& \underline{99.5} & 0.818 & \underline{-11.54}
& \textbf{100.0} & \textbf{0.843} & \textbf{-11.33} \\

& $3\times$
& \textbf{100.0} & \underline{1.208} & \underline{-11.20}
& \underline{99.5} & 1.179 & -11.80
& 99.0 & 1.101 & -12.24
& 99.0 & 1.179 & -11.23
& 97.5 & \textbf{1.244} & \textbf{-10.99} \\

\midrule

\multirow{3}{*}{\textbf{Can}}
& $1\times$
& 94.0 & 0.166 & -15.87
& \underline{95.0} & \underline{0.168} & -16.38
& 94.0 & 0.167 & \underline{-15.37}
& 94.5 & \underline{0.168} & -16.03
& \textbf{97.0} & \textbf{0.170} & \textbf{-15.12} \\

& $2\times$
& \textbf{96.0} & \underline{0.328} & -15.37
& 90.5 & 0.316 & -15.48
& 94.5 & 0.321 & \underline{-14.89}
& \textbf{96.0} & \textbf{0.331} & -15.27
& \underline{95.0} & 0.324 & \textbf{-14.53} \\

& $3\times$
& \textbf{97.0} & 0.448 & -15.18
& 91.5 & \underline{0.455} & \underline{-14.87}
& 91.5 & 0.424 & -15.08
& 93.5 & 0.440 & -15.11
& \underline{96.0} & \textbf{0.476} & \textbf{-13.62} \\

\midrule

\multirow{3}{*}{\textbf{Stack}}
& $1\times$
& \textbf{100.0} & 0.187 & \underline{-15.33}
& \textbf{100.0} & 0.190 & -15.52
& \underline{99.0} & 0.172 & -16.43
& \textbf{100.0} & \underline{0.192} & -15.50
& \textbf{100.0} & \textbf{0.198} & \textbf{-15.28} \\

& $2\times$
& \underline{99.5} & 0.359 & \underline{-14.75}
& \textbf{100.0} & \underline{0.367} & -15.15
& 99.0 & 0.336 & -15.51
& \underline{99.5} & 0.360 & -14.86
& \textbf{100.0} & \textbf{0.380} & \textbf{-14.02} \\

& $3\times$
& \underline{98.5} & \underline{0.495} & -14.72
& 97.5 & 0.484 & -15.25
& \textbf{99.5} & 0.452 & -15.40
& \underline{98.5} & \underline{0.495} & \underline{-14.60}
& 97.5 & \textbf{0.516} & \textbf{-13.94} \\

\midrule

\multirow{3}{*}{\textbf{Square}}
& $1\times$
& \underline{82.5} & \underline{0.109} & \underline{-16.96}
& 75.0 & 0.097 & -17.41
& 81.0 & 0.098 & -18.11
& 79.0 & 0.107 & -17.05
& \textbf{88.0} & \textbf{0.119} & \textbf{-16.50} \\

& $2\times$
& 69.5 & 0.181 & -17.49
& 67.5 & 0.172 & -18.10
& \underline{77.5} & \underline{0.193} & -17.84
& 67.5 & 0.180 & \underline{-17.35}
& \textbf{78.5} & \textbf{0.219} & \textbf{-16.34} \\

& $3\times$
& 59.0 & 0.205 & -18.55
& 54.0 & 0.190 & -19.21
& \underline{65.5} & \underline{0.215} & -18.68
& 59.5 & 0.214 & \underline{-18.18}
& \textbf{67.0} & \textbf{0.270} & \textbf{-16.78} \\

\midrule

\multirow{3}{*}{\textbf{Mug}}
& $1\times$
& 59.0 & 0.015 & -19.85
& \underline{65.0} & \underline{0.020} & -20.24
& 57.0 & 0.011 & -20.51
& 56.0 & 0.012 & \underline{-19.84}
& \textbf{67.5} & \textbf{0.024} & \textbf{-19.53} \\

& $2\times$
& 60.5 & 0.045 & -20.36
& \underline{69.0} & \underline{0.062} & -20.69
& 64.5 & 0.049 & -20.74
& 56.0 & 0.039 & \underline{-20.26}
& \textbf{70.5} & \textbf{0.064} & \textbf{-19.35} \\

& $3\times$
& 48.0 & 0.039 & -21.46
& 58.5 & \underline{0.066} & -21.23
& \underline{59.0} & 0.056 & -21.35
& 57.0 & 0.057 & \underline{-20.81}
& \textbf{61.0} & \textbf{0.073} & \textbf{-19.79} \\

\bottomrule
\end{tabular}
}
\end{table*}

%% file: tables/T_delay_results_table_updated.tex
\begin{table*}[ht]
\centering
\caption{
Simulation results on five tasks under different inference delays at
the nominal execution speed ($1\times$). We report success rate
(\textbf{SR}, \%), throughput-with-regret (\textbf{TPR}), and log
dimensionless jerk (\textbf{LDLJ}). Higher is better for all metrics.
Best and second-best results under each task and delay are shown in
\textbf{bold} and \underline{underlined}, respectively.
}
\label{tab:simulation_delay_results}

\scriptsize
\setlength{\tabcolsep}{3.2pt}
\renewcommand{\arraystretch}{1.05}

\resizebox{\textwidth}{!}{
\begin{tabular}{
cc
ccc
ccc
ccc
ccc
ccc
}
\toprule
&
&
\multicolumn{3}{c}{\textbf{Naive Async}}
&
\multicolumn{3}{c}{\textbf{Temporal Ensemble}}
&
\multicolumn{3}{c}{\textbf{TT-RTC}}
&
\multicolumn{3}{c}{\textbf{REMAC}}
&
\multicolumn{3}{c}{\textbf{RRTC~(Ours)}} \\
\cmidrule(lr){3-5}
\cmidrule(lr){6-8}
\cmidrule(lr){9-11}
\cmidrule(lr){12-14}
\cmidrule(lr){15-17}

\textbf{Task}
&
\textbf{Delay (ms)}
&
\textbf{SR$\uparrow$}
& \textbf{TPR$\uparrow$}
& \textbf{LDLJ$\uparrow$}
&
\textbf{SR$\uparrow$}
& \textbf{TPR$\uparrow$}
& \textbf{LDLJ$\uparrow$}
&
\textbf{SR$\uparrow$}
& \textbf{TPR$\uparrow$}
& \textbf{LDLJ$\uparrow$}
&
\textbf{SR$\uparrow$}
& \textbf{TPR$\uparrow$}
& \textbf{LDLJ$\uparrow$}
&
\textbf{SR$\uparrow$}
& \textbf{TPR$\uparrow$}
& \textbf{LDLJ$\uparrow$} \\
\midrule

\multirow{3}{*}{\textbf{Lift}}
& 50
& 98.0 & \underline{0.420} & \underline{-12.24}
& 97.5 & 0.387 & -12.74
& \underline{99.0} & 0.381 & -14.10
& 97.5 & 0.410 & -12.39
& \textbf{99.5} & \textbf{0.426} & \textbf{-12.17} \\

& 100
& 97.5 & \underline{0.407} & \underline{-12.56}
& \textbf{99.0} & 0.386 & -12.86
& \underline{98.5} & 0.375 & -14.10
& 98.0 & 0.401 & -12.62
& \underline{98.5} & \textbf{0.409} & \textbf{-12.54} \\

& 200
& 98.0 & \underline{0.395} & -12.63
& 98.0 & 0.386 & \underline{-12.62}
& \underline{98.5} & 0.367 & -13.97
& \textbf{99.0} & 0.394 & \textbf{-12.56}
& \textbf{99.0} & \textbf{0.401} & \textbf{-12.56} \\

\midrule

\multirow{3}{*}{\textbf{Can}}
& 50
& \textbf{96.5} & 0.167 & -16.43
& \underline{96.0} & \textbf{0.169} & -16.21
& 89.5 & 0.154 & \underline{-15.70}
& 95.0 & 0.165 & -16.57
& 95.0 & \underline{0.168} & \textbf{-15.50} \\

& 100
& \underline{94.0} & 0.162 & -16.26
& 93.5 & \underline{0.164} & -16.29
& 92.5 & 0.163 & \underline{-15.48}
& \underline{94.0} & 0.163 & -16.42
& \textbf{97.0} & \textbf{0.169} & \textbf{-15.18} \\

& 200
& 94.0 & 0.166 & -15.87
& \underline{95.0} & \underline{0.168} & -16.38
& 94.0 & 0.167 & \underline{-15.37}
& 94.5 & \underline{0.168} & -16.03
& \textbf{97.0} & \textbf{0.170} & \textbf{-15.12} \\

\midrule

\multirow{3}{*}{\textbf{Stack}}
& 50
& 98.0 & 0.188 & \underline{-14.77}
& \textbf{100.0} & \underline{0.191} & -15.49
& \underline{99.5} & 0.174 & -16.58
& \underline{99.5} & \textbf{0.200} & -15.27
& \underline{99.5} & \underline{0.191} & \textbf{-14.60} \\

& 100
& 99.0 & \underline{0.195} & \textbf{-15.00}
& \underline{99.5} & 0.190 & -16.08
& \underline{99.5} & 0.174 & -16.52
& \textbf{100.0} & \textbf{0.197} & -15.40
& \underline{99.5} & 0.187 & \underline{-15.15} \\

& 200
& \textbf{100.0} & 0.187 & \underline{-15.33}
& \textbf{100.0} & 0.190 & -15.52
& \underline{99.0} & 0.172 & -16.43
& \textbf{100.0} & \underline{0.192} & -15.50
& \textbf{100.0} & \textbf{0.198} & \textbf{-15.28} \\

\midrule

\multirow{3}{*}{\textbf{Square}}
& 50
& \underline{86.5} & \underline{0.120} & \underline{-15.99}
& 79.0 & 0.106 & -17.32
& 86.0 & 0.108 & -18.04
& 81.5 & 0.114 & -16.44
& \textbf{89.0} & \textbf{0.125} & \textbf{-15.77} \\

& 100
& \underline{85.5} & \underline{0.119} & \underline{-16.38}
& 78.5 & 0.103 & -17.68
& 82.5 & 0.102 & -18.16
& 81.5 & 0.112 & -16.73
& \textbf{87.5} & \textbf{0.122} & \textbf{-16.17} \\

& 200
& \underline{82.5} & \underline{0.109} & \underline{-16.96}
& 75.0 & 0.097 & -17.41
& 81.0 & 0.098 & -18.11
& 79.0 & 0.107 & -17.05
& \textbf{88.0} & \textbf{0.119} & \textbf{-16.50} \\

\midrule

\multirow{3}{*}{\textbf{Mug}}
& 50
& \underline{63.5} & \underline{0.020} & \underline{-19.50}
& 61.0 & 0.015 & -20.93
& 61.5 & 0.016 & -20.73
& 51.0 & 0.007 & -19.70
& \textbf{70.0} & \textbf{0.027} & \textbf{-19.24} \\

& 100
& 55.0 & 0.011 & \underline{-19.79}
& \underline{62.0} & \underline{0.017} & -20.82
& 57.5 & 0.011 & -20.72
& 53.5 & 0.009 & -19.84
& \textbf{71.5} & \textbf{0.029} & \textbf{-19.43} \\

& 200
& 59.0 & 0.015 & -19.85
& \underline{65.0} & \underline{0.020} & -20.24
& 57.0 & 0.011 & -20.51
& 56.0 & 0.012 & \underline{-19.84}
& \textbf{67.5} & \textbf{0.024} & \textbf{-19.53} \\

\bottomrule
\end{tabular}
}
\end{table*}

%% file: tables/T_simulation_ablation.tex
\begin{table*}[h]
\centering
\caption{
Ablation results on five simulation tasks at the nominal execution
speed ($1\times$). We report success rate (\textbf{SR}, \%),
throughput-with-regret (\textbf{TPR}), and log dimensionless jerk
(\textbf{LDLJ}). Higher is better for all metrics. ``Average'' denotes
the unweighted mean across the five tasks. Best results under each task
are shown in \textbf{bold}.
}
\label{tab:ablation_results}

\small
\setlength{\tabcolsep}{7pt}
\renewcommand{\arraystretch}{1.08}

\begin{tabular}{llccc}
\toprule
\textbf{Task}
&
\textbf{Variant}
&
\textbf{SR$\uparrow$}
&
\textbf{TPR$\uparrow$}
&
\textbf{LDLJ$\uparrow$}
\\
\midrule

\multirow{7}{*}{\textbf{Lift}}
& Full model
& \textbf{99.0} & \textbf{0.401} & \textbf{-12.56} \\

& w/o Re-anchoring
& 97.5 & 0.390 & -13.30 \\

& w/o Prefix Conditioning
& 98.0 & 0.392 & -12.91 \\

& w/o Tracking-error Injection
& 95.5 & 0.381 & -13.00 \\

& w/o Pseudo-error Training
& 96.0 & 0.380 & -13.02 \\

& TT-RTC + Re-anchoring
& 95.0 & 0.357 & -14.33 \\

& REMAC + Re-anchoring
& 98.0 & 0.391 & -12.74 \\

\midrule

\multirow{7}{*}{\textbf{Can}}
& Full model
& \textbf{97.0} & \textbf{0.170} & \textbf{-15.12} \\

& w/o Re-anchoring
& 95.5 & 0.161 & -16.28 \\

& w/o Prefix Conditioning
& 96.5 & 0.163 & -15.89 \\

& w/o Tracking-error Injection
& 96.0 & 0.160 & -15.21 \\

& w/o Pseudo-error Training
& \textbf{97.0} & 0.164 & -15.82 \\

& TT-RTC + Re-anchoring
& 95.0 & 0.165 & -15.42 \\

& REMAC + Re-anchoring
& 96.5 & \textbf{0.170} & -15.96 \\

\midrule

\multirow{7}{*}{\textbf{Stack}}
& Full model
& \textbf{100.0} & \textbf{0.198} & \textbf{-15.28} \\

& w/o Re-anchoring
& 97.0 & 0.182 & -16.43 \\

& w/o Prefix Conditioning
& 98.0 & 0.184 & -15.36 \\

& w/o Tracking-error Injection
& 99.5 & 0.185 & -15.38 \\

& w/o Pseudo-error Training
& 98.5 & 0.178 & -15.50 \\

& TT-RTC + Re-anchoring
& 98.5 & 0.173 & -16.51 \\

& REMAC + Re-anchoring
& 96.5 & 0.184 & -15.68 \\

\midrule

\multirow{7}{*}{\textbf{Square}}
& Full model
& \textbf{88.0} & \textbf{0.119} & \textbf{-16.50} \\

& w/o Re-anchoring
& 83.0 & 0.113 & -17.37 \\

& w/o Prefix Conditioning
& 80.5 & 0.096 & -17.22 \\

& w/o Tracking-error Injection
& 83.0 & 0.112 & -16.42 \\

& w/o Pseudo-error Training
& 79.0 & 0.102 & -16.83 \\

& TT-RTC + Re-anchoring
& 79.5 & 0.106 & -18.05 \\

& REMAC + Re-anchoring
& 76.0 & 0.101 & -17.20 \\

\midrule

\multirow{7}{*}{\textbf{Mug}}
& Full model
& \textbf{67.5} & \textbf{0.024} & \textbf{-19.53} \\

& w/o Re-anchoring
& 53.5 & 0.009 & -21.04 \\

& w/o Prefix Conditioning
& 62.0 & 0.015 & -19.73 \\

& w/o Tracking-error Injection
& 63.5 & 0.020 & -19.99 \\

& w/o Pseudo-error Training
& 61.5 & 0.017 & -19.62 \\

& TT-RTC + Re-anchoring
& 60.0 & 0.022 & -20.58 \\

& REMAC + Re-anchoring
& 54.0 & 0.010 & -19.98 \\

\midrule

\multirow{7}{*}{\textbf{Average}}
& Full model
& \textbf{90.3} & \textbf{0.182} & \textbf{-15.80} \\

& w/o Re-anchoring
& 85.3 & 0.171 & -16.88 \\

& w/o Prefix Conditioning
& 87.0 & 0.170 & -16.22 \\

& w/o Tracking-error Injection
& 87.5 & 0.172 & -16.00 \\

& w/o Pseudo-error Training
& 86.4 & 0.168 & -16.16 \\

& TT-RTC + Re-anchoring
& 85.6 & 0.165 & -16.98 \\

& REMAC + Re-anchoring
& 84.2 & 0.171 & -16.31 \\

\bottomrule
\end{tabular}
\end{table*}

%% file: iclr2027_conference.bib
@article{chi2024universal,
  title={Universal manipulation interface: In-the-wild robot teaching without in-the-wild robots},
  author={Chi, Cheng and Xu, Zhenjia and Pan, Chuer and Cousineau, Eric and Burchfiel, Benjamin and Feng, Siyuan and Tedrake, Russ and Song, Shuran},
  journal={arXiv preprint arXiv:2402.10329},
  year={2024}
}

@article{black2025real,
  title={Real-time execution of action chunking flow policies},
  author={Black, Kevin and Galliker, Manuel Y and Levine, Sergey},
  journal={arXiv preprint arXiv:2506.07339},
  year={2025}
}

@article{arachchige2025sail,
  title={Sail: Faster-than-demonstration execution of imitation learning policies},
  author={Arachchige, Nadun Ranawaka and Chen, Zhenyang and Jung, Wonsuhk and Shin, Woo Chul and Bansal, Rohan and Barroso, Pierre and He, Yu Hang and Lin, Yingyang Celine and Joffe, Benjamin and Kousik, Shreyas and others},
  journal={arXiv preprint arXiv:2506.11948},
  year={2025}
}

@article{tang2025vlash,
  title={Vlash: Real-time vlas via future-state-aware asynchronous inference},
  author={Tang, Jiaming and Sun, Yufei and Zhao, Yilong and Yang, Shang and Lin, Yujun and Zhang, Zhuoyang and Hou, James and Lu, Yao and Liu, Zhijian and Han, Song},
  journal={arXiv preprint arXiv:2512.01031},
  year={2025}
}

@article{kim2024openvla,
  title={Openvla: An open-source vision-language-action model},
  author={Kim, Moo Jin and Pertsch, Karl and Karamcheti, Siddharth and Xiao, Ted and Balakrishna, Ashwin and Nair, Suraj and Rafailov, Rafael and Foster, Ethan and Lam, Grace and Sanketi, Pannag and others},
  journal={arXiv preprint arXiv:2406.09246},
  year={2024}
}

@article{team2024octo,
  title={Octo: An open-source generalist robot policy},
  author={{Octo Model Team} and Ghosh, Dibya and Walke, Homer and Pertsch, Karl and Black, Kevin and Mees, Oier and Dasari, Sudeep and Hejna, Joey and Kreiman, Tobias and Xu, Charles and others},
  journal={arXiv preprint arXiv:2405.12213},
  year={2024}
}

@article{fu2024mobile,
  title={Mobile aloha: Learning bimanual mobile manipulation with low-cost whole-body teleoperation},
  author={Fu, Zipeng and Zhao, Tony Z and Finn, Chelsea},
  journal={arXiv preprint arXiv:2401.02117},
  year={2024}
}

@article{black2025training,
  title={Training-time action conditioning for efficient real-time chunking},
  author={Black, Kevin and Ren, Allen Z and Equi, Michael and Levine, Sergey},
  journal={arXiv preprint arXiv:2512.05964},
  year={2025}
}

@article{liu2025fastumi,
  title={FastUMI-100K: Advancing Data-driven Robotic Manipulation with a Large-scale UMI-style Dataset},
  author={Liu, Kehui and Jia, Zhongjie and Li, Yang and Chen, Pengan and Liu, Song and Liu, Xin and Zhang, Pingrui and Song, Haoming and Ye, Xinyi and Cao, Nieqing and others},
  journal={arXiv preprint arXiv:2510.08022},
  year={2025}
}

@article{liu2026rdt2,
  title={RDT2: Exploring the Scaling Limit of UMI Data Towards Zero-Shot Cross-Embodiment Generalization},
  author={Liu, Songming and Li, Bangguo and Ma, Kai and Wu, Lingxuan and Tan, Hengkai and Ouyang, Xiao and Su, Hang and Zhu, Jun},
  journal={arXiv preprint arXiv:2602.03310},
  year={2026}
}

@article{feng2026demystifying,
  title={Demystifying action space design for robotic manipulation policies},
  author={Feng, Yuchun and Zheng, Jinliang and Wang, Zhihao and Liu, Dongxiu and Li, Jianxiong and Pang, Jiangmiao and Wang, Tai and Zhan, Xianyuan},
  journal={arXiv preprint arXiv:2602.23408},
  year={2026}
}

@article{intelligence2025pi_,
  title={pi0.5: a Vision-Language-Action Model with Open-World Generalization},
  author={{Physical Intelligence} and Black, Kevin and Brown, Noah and Darpinian, James and Dhabalia, Karan and Driess, Danny and Esmail, Adnan and Equi, Michael and Finn, Chelsea and Fusai, Niccolo and others},
  journal={arXiv preprint arXiv:2504.16054},
  year={2025}
}

@article{chi2025diffusion,
  title={Diffusion policy: Visuomotor policy learning via action diffusion},
  author={Chi, Cheng and Xu, Zhenjia and Feng, Siyuan and Cousineau, Eric and Du, Yilun and Burchfiel, Benjamin and Tedrake, Russ and Song, Shuran},
  journal={The International Journal of Robotics Research},
  volume={44},
  number={10-11},
  pages={1684--1704},
  year={2025},
  publisher={Sage Publications Sage UK: London, England}
}

@article{zhao2023learning,
  title={Learning fine-grained bimanual manipulation with low-cost hardware},
  author={Zhao, Tony Z and Kumar, Vikash and Levine, Sergey and Finn, Chelsea},
  journal={arXiv preprint arXiv:2304.13705},
  year={2023}
}

@inproceedings{wang2026real,
  title={Real-time robot execution with masked action chunking},
  author={Wang, Haoxuan and Zhang, Gengyu and Yan, Yan and Shang, Yuzhang and Kompella, Ramana and Liu, Gaowen},
  booktitle={International Conference on Learning Representations},
  volume={2026},
  pages={120161--120179},
  year={2026}
}

@article{bjorck2025gr00t,
  title={Gr00t n1: An open foundation model for generalist humanoid robots},
  author={Bjorck, Johan and Casta{\~n}eda, Fernando and Cherniadev, Nikita and Da, Xingye and Ding, Runyu and Fan, Linxi and Fang, Yu and Fox, Dieter and Hu, Fengyuan and Huang, Spencer and others},
  journal={arXiv preprint arXiv:2503.14734},
  year={2025}
}

@article{kim2025fine,
  title={Fine-tuning vision-language-action models: Optimizing speed and success},
  author={Kim, Moo Jin and Finn, Chelsea and Liang, Percy},
  journal={arXiv preprint arXiv:2502.19645},
  year={2025}
}

@article{wang2026practical,
  title={A practical guide for incorporating symmetry in diffusion policy},
  author={Wang, Dian and Hu, Boce and Song, Shuran and Walters, Robin and Platt, Robert},
  journal={Advances in Neural Information Processing Systems},
  volume={38},
  pages={94105--94130},
  year={2026}
}

@article{zhao2026apex,
  title={APEX: Adaptive Policy Execution for Precise Manipulation},
  author={Zhao, Mengfei and Jiang, Chenxi and An, Tuo and Jia, Jindou and Yang, Jianfei},
  journal={arXiv preprint arXiv:2606.16504},
  year={2026}
}

@article{mandlekar2023mimicgen,
  title={Mimicgen: A data generation system for scalable robot learning using human demonstrations},
  author={Mandlekar, Ajay and Nasiriany, Soroush and Wen, Bowen and Akinola, Iretiayo and Narang, Yashraj and Fan, Linxi and Zhu, Yuke and Fox, Dieter},
  journal={arXiv preprint arXiv:2310.17596},
  year={2023}
}

@article{mandlekar2021matters,
  title={What matters in learning from offline human demonstrations for robot manipulation},
  author={Mandlekar, Ajay and Xu, Danfei and Wong, Josiah and Nasiriany, Soroush and Wang, Chen and Kulkarni, Rohun and Fei-Fei, Li and Savarese, Silvio and Zhu, Yuke and Mart{\'\i}n-Mart{\'\i}n, Roberto},
  journal={arXiv preprint arXiv:2108.03298},
  year={2021}
}

@inproceedings{borges2018htc,
  title={HTC vive: Analysis and accuracy improvement},
  author={Borges, Miguel and Symington, Andrew and Coltin, Brian and Smith, Trey and Ventura, Rodrigo},
  booktitle={2018 IEEE/RSJ International Conference on Intelligent Robots and Systems (IROS)},
  pages={2610--2615},
  year={2018},
  organization={IEEE}
}

@misc{universal2025technical,
  title={Technical specification},
  author={Universal Robots, A and Energivej, S},
  year={2025}
}

@article{dawson1990robust,
  title={Robust control for the tracking of robot motion},
  author={Dawson, DM and Qu, Z and Lewis, FL and Dorsey, JF},
  journal={International Journal of Control},
  volume={52},
  number={3},
  pages={581--595},
  year={1990},
  publisher={Taylor \& Francis}
}

@article{klanvcar2007tracking,
  title={Tracking-error model-based predictive control for mobile robots in real time},
  author={Klan{\v{c}}ar, Gregor and {\v{S}}krjanc, Igor},
  journal={Robotics and autonomous systems},
  volume={55},
  number={6},
  pages={460--469},
  year={2007},
  publisher={Elsevier}
}

@inproceedings{zhang2023adding,
  title={Adding conditional control to text-to-image diffusion models},
  author={Zhang, Lvmin and Rao, Anyi and Agrawala, Maneesh},
  booktitle={2023 IEEE/CVF International Conference on Computer Vision (ICCV)},
  pages={3813--3824},
  year={2023},
  organization={IEEE}
}

@article{ho2020denoising,
  title={Denoising diffusion probabilistic models},
  author={Ho, Jonathan and Jain, Ajay and Abbeel, Pieter},
  journal={Advances in neural information processing systems},
  volume={33},
  pages={6840--6851},
  year={2020}
}

@inproceedings{perez2018film,
  title={Film: Visual reasoning with a general conditioning layer},
  author={Perez, Ethan and Strub, Florian and De Vries, Harm and Dumoulin, Vincent and Courville, Aaron},
  booktitle={Proceedings of the AAAI conference on artificial intelligence},
  volume={32},
  year={2018}
}

@inproceedings{peebles2023scalable,
  title={Scalable diffusion models with transformers},
  author={Peebles, William and Xie, Saining},
  booktitle={2023 IEEE/CVF International Conference on Computer Vision (ICCV)},
  pages={4172--4182},
  year={2023},
  organization={IEEE}
}

@article{lin2022planning,
  title={Planning with spatial-temporal abstraction from point clouds for deformable object manipulation},
  author={Lin, Xingyu and Qi, Carl and Zhang, Yunchu and Huang, Zhiao and Fragkiadaki, Katerina and Li, Yunzhu and Gan, Chuang and Held, David},
  journal={arXiv preprint arXiv:2210.15751},
  year={2022}
}

@inproceedings{ranjbar2021residual,
  title={Residual feedback learning for contact-rich manipulation tasks with uncertainty},
  author={Ranjbar, Alireza and Vien, Ngo Anh and Ziesche, Hanna and Boedecker, Joschka and Neumann, Gerhard},
  booktitle={2021 IEEE/RSJ International conference on intelligent robots and systems (IROS)},
  pages={2383--2390},
  year={2021},
  organization={IEEE}
}

@article{chen2023sequential,
  title={Sequential dexterity: Chaining dexterous policies for long-horizon manipulation},
  author={Chen, Yuanpei and Wang, Chen and Fei-Fei, Li and Liu, C Karen},
  journal={arXiv preprint arXiv:2309.00987},
  year={2023}
}

@article{loshchilov2017decoupled,
  title={Decoupled weight decay regularization},
  author={Loshchilov, Ilya and Hutter, Frank},
  journal={arXiv preprint arXiv:1711.05101},
  year={2017}
}

@article{loshchilov2016sgdr,
  title={Sgdr: Stochastic gradient descent with warm restarts},
  author={Loshchilov, Ilya and Hutter, Frank},
  journal={arXiv preprint arXiv:1608.03983},
  year={2016}
}

@article{zhang2019root,
  title={Root mean square layer normalization},
  author={Zhang, Biao and Sennrich, Rico},
  journal={Advances in neural information processing systems},
  volume={32},
  year={2019}
}

@inproceedings{ronneberger2015u,
  title={U-net: Convolutional networks for biomedical image segmentation},
  author={Ronneberger, Olaf and Fischer, Philipp and Brox, Thomas},
  booktitle={International Conference on Medical image computing and computer-assisted intervention},
  pages={234--241},
  year={2015},
  organization={Springer}
}

@article{balasubramanian2011robust,
  title={A robust and sensitive metric for quantifying movement smoothness},
  author={Balasubramanian, Sivakumar and Melendez-Calderon, Alejandro and Burdet, Etienne},
  journal={IEEE transactions on biomedical engineering},
  volume={59},
  number={8},
  pages={2126--2136},
  year={2011},
  publisher={IEEE}
}

@article{zhu2020robosuite,
  title={robosuite: A modular simulation framework and benchmark for robot learning},
  author={Zhu, Yuke and Wong, Josiah and Mandlekar, Ajay and Mart{\'\i}n-Mart{\'\i}n, Roberto and Joshi, Abhishek and Lin, Kevin and Maddukuri, Abhiram and Nasiriany, Soroush and Zhu, Yifeng},
  journal={arXiv preprint arXiv:2009.12293},
  year={2020}
}

@ARTICLE{yu2026wm,
  author={Yu, Anlan and Chen, Zaishu and Song, Peili and Hong, Zhiqing and Wang, Haotian and Xia, Ziwei and Zhang, Desheng and He, Tian and Ding, Yi and Zhang, Daqing},
  journal={IEEE Robotics and Automation Letters}, 
  title={WM-DAgger: Enabling Efficient Data Aggregation for Imitation Learning With World Models}, 
  year={2026},
  volume={11},
  number={12},
  pages={14085-14092},
  doi={10.1109/LRA.2026.3739564}}

@article{yu2026towards,
  title={Towards a Data Flywheel for Embodied Intelligence in Logistics},
  author={Yu, Anlan and Chen, Zaishu and Hong, Zhiqing and Zhang, Daqing},
  journal={arXiv preprint arXiv:2606.05960},
  year={2026}
}

@article{sun2026hugin,
  title={Hugin: Enhancing Vision-Language Planning for Autonomous Logistics Sorting},
  author={Sun, Xikai and Zhou, Cangtian and Liu, Kebin and Ma, Ke and Wang, Xu and Chen, Zaishu and Wang, Haotian and Liu, Li and Liu, Yunhao},
  journal={arXiv preprint arXiv:2608.11692},
  year={2026}
}

@article{hao2026bio,
title={Bio-inspired cognitive navigation for robots},
author={Hao, Zhaotie and Guo, Bin and Ding, Yasan and Li, Linwei and Liu, Shiqi and Gao, Tingting and Liu, Sicong and Yu, Zhiwen},
journal={Nature Reviews Electrical Engineering},
pages={1--13},
year={2026},
publisher={Nature Publishing Group UK, London}
}
